\documentclass[10pt,twocolumn]{article}
\usepackage[letterpaper,left=0.75in,right=0.75in,top=0.6in,bottom=0.8in,footskip=24pt,columnsep=0.25in]{geometry}
\usepackage{lmodern}   
\usepackage{times}     
\usepackage[utf8]{inputenc}
\usepackage[T1]{fontenc}
\usepackage{microtype}
\usepackage{amsmath,amssymb}
\usepackage{graphicx}
\usepackage{url}
\usepackage{natbib}            
\usepackage{bm}
\usepackage{booktabs,multirow,array}
\usepackage{float}             
\usepackage{placeins}          
\newcolumntype{P}[1]{>{\raggedright\arraybackslash}p{#1}}
\usepackage{xcolor}
\usepackage[font=small,labelfont=bf]{caption}
\usepackage[colorlinks,linkcolor=blue!55!black,citecolor=blue!55!black,urlcolor=blue!55!black]{hyperref}

\usepackage{amsthm}
\makeatletter
\@ifundefined{proposition}{\newtheorem{proposition}{Proposition}}{}
\@ifundefined{remark}{%
  \@ifundefined{theoremstyle}{}{\theoremstyle{remark}}%
  \newtheorem{remark}{Remark}%
  \@ifundefined{theoremstyle}{}{\theoremstyle{plain}}}{}
\@ifundefined{proof}{\newenvironment{proof}{\par\noindent\emph{Proof.}\ }{\hfill$\square$\par}}{}
\makeatother

\usepackage{tikz}
\usetikzlibrary{positioning,arrows.meta,fit,backgrounds,calc,shadows}
\definecolor{dfblue}{HTML}{2A78D6}
\definecolor{dforange}{HTML}{EB6834}
\definecolor{dfaqua}{HTML}{1BAF7A}
\definecolor{nvgreen}{HTML}{76B900}  
\definecolor{dflocal}{HTML}{DCEAFB}
\definecolor{dfglobal}{HTML}{EFEEEA}
\definecolor{dfcorr}{HTML}{D3F1E6}
\definecolor{dfink}{HTML}{0B0B0B}
\definecolor{dfinktwo}{HTML}{52514E}
\definecolor{dfinkthree}{HTML}{8D8C88}

\definecolor{todored}{RGB}{200,0,0}

\newsavebox{\fitbox}
\newcommand{\fitwidth}[1]{\sbox{\fitbox}{#1}%
  \ifdim\wd\fitbox>\linewidth\resizebox{\linewidth}{!}{\usebox{\fitbox}}\else\usebox{\fitbox}\fi}

\newcommand{\R}{\mathbb{R}}

\DeclareMathOperator{\LN}{LN}
\DeclareMathOperator{\softmax}{softmax}
\DeclareMathOperator{\lse}{lse}
\DeclareMathOperator{\MLP}{MLP}
\DeclareMathOperator{\clip}{clip}

\newcommand{\pos}{\bm{x}}

\newcommand{\acc}{\bm{a}}
\newcommand{\lat}{\bm{h}}
\newcommand{\tcode}{\bm{\tau}}
\newcommand{\dt}{\Delta t}
\newcommand{\Nk}{\mathcal{N}}

\newcommand{\DeFormer}{DeFormer}
\newcommand{\DeFormerNC}{\DeFormer{} predictor}  
\newcommand{\GeoFLARE}{GeoTransolver}
\newcommand{\YarisData}{PX Yaris}

\newcommand{\mm}{\,\mathrm{mm}}
\newcommand{\ms}{\,\mathrm{ms}}

\newcommand{\PctCrashAutomotiveHPC}{50}
\newcommand{\YarisTotalNodes}{1{,}480{,}590}
\newcommand{\YarisSims}{99}
\newcommand{\YarisTrainCases}{69}
\newcommand{\YarisTestCases}{10}
\newcommand{\YarisFramesMin}{94}
\newcommand{\YarisFramesMax}{152}
\newcommand{\YarisKeptNodes}{1{,}480{,}410}
\newcommand{\YarisExcluded}{180}
\newcommand{\YarisFlyAway}{106}
\newcommand{\YarisWall}{74}
\newcommand{\YarisParts}{851}
\newcommand{\YarisNoMeshEdgeShare}{15}
\newcommand{\YarisEpochs}{60}
\newcommand{\YarisGPUs}{16}
\newcommand{\CorLayers}{8}
\newcommand{\CorWidth}{128}
\newcommand{\YarisWallClockHours}{6.6}
\newcommand{\StrideOneEpochs}{15}
\newcommand{\PenaltyEarlyEpoch}{25}
\newcommand{\PenaltyDivergedEpoch}{30}
\newcommand{\LongBudgetEpochs}{120}
\newcommand{\LongBudgetFlatFrom}{75}
\newcommand{\LRPeakMant}{2}
\newcommand{\KernelMeshM}{0.38}
\newcommand{\KernelFusedMs}{30}
\newcommand{\KernelFusedGiB}{9.2}
\newcommand{\KernelGatherMs}{216}
\newcommand{\KernelGatherGiB}{40.1}
\newcommand{\MatchedWidth}{320}
\newcommand{\ParamsGeoflareTCM}{6.73\,M}
\newcommand{\ParamsGeoMatchedM}{9.63\,M}
\newcommand{\YarisParamsM}{9.67\,M}
\newcommand{\ParamsDeFormerM}{10.92\,M}
\newcommand{\ParamsTransolverM}{4.54\,M}
\newcommand{\ParamsTransolverWideM}{7.07\,M}
\newcommand{\ParamsTransolverDefM}{6.93\,M}
\newcommand{\ParamsTransolverDefCorM}{8.18\,M}
\newcommand{\AuditTestRecall}{42}
\newcommand{\AuditTestPrecision}{46}
\newcommand{\AuditTestRecallFirst}{63}
\newcommand{\AuditTestRecallLast}{34}
\newcommand{\AuditTestProvRecall}{27}
\newcommand{\AuditTestProvPrecision}{24}
\newcommand{\AuditTestInvisible}{78}
\newcommand{\YarisARAttnTest}{8.73}
\newcommand{\YarisTCRolloutFramesTest}{6.69}
\newcommand{\YarisGeoRolloutFramesTest}{8.25}
\newcommand{\SideOverFacet}{7}
\newcommand{\NewContactMaxShare}{3}
\newcommand{\TempMeanTest}{6.63}
\newcommand{\TempCtrlMeanTest}{6.43}
\newcommand{\TempMissedTest}{31}
\newcommand{\TempCtrlMissedTest}{19}
\newcommand{\TempSecondDiffTest}{1.52}
\newcommand{\TempCtrlSecondDiffTest}{1.84}
\newcommand{\PulsePeakGeoTest}{2.25}
\newcommand{\PulsePeakNCTest}{0.92}
\newcommand{\PulsePeakCorTest}{0.93}
\newcommand{\PulseTimeGeoTest}{1.8}
\newcommand{\PulseTimeNCTest}{1.0}
\newcommand{\PulseTimeCorTest}{0.8}
\newcommand{\PulseOlcGeoTest}{0.44}
\newcommand{\PulseOlcNCTest}{0.25}
\newcommand{\PulseOlcCorTest}{0.26}
\newcommand{\PulseCrushGeoTest}{2.8}
\newcommand{\PulseCrushNCTest}{3.1}
\newcommand{\PulseCrushCorTest}{3.1}
\newcommand{\PulseDvGeoTest}{0.13}
\newcommand{\PulseDvNCTest}{0.06}
\newcommand{\PulseDvCorTest}{0.06}
\newcommand{\PulseZeroGeoTest}{0.65}
\newcommand{\PulseZeroNCTest}{0.41}
\newcommand{\PulseZeroCorTest}{0.41}
\newcommand{\PulseWaveGeoTest}{0.118}
\newcommand{\PulseWaveNCTest}{0.051}
\newcommand{\PulseWaveCorTest}{0.051}
\newcommand{\PulseRawPeakGeoTest}{44.4}
\newcommand{\PulseRawPeakCorTest}{15.0}
\newcommand{\PulseTruePeakRawTest}{38.1}
\newcommand{\PulseTruePeakTest}{36.2}
\newcommand{\PulseBiasTimeTest}{5.4}
\newcommand{\IntrAngleGeoTest}{1.23}
\newcommand{\IntrAngleNCTest}{0.81}
\newcommand{\IntrAngleCorTest}{0.78}
\newcommand{\IntrApLPeakGeoTest}{16.5}
\newcommand{\IntrApLPeakNCTest}{7.2}
\newcommand{\IntrApLPeakCorTest}{3.3}
\newcommand{\IntrApLRmsGeoTest}{9.0}
\newcommand{\IntrApLRmsNCTest}{4.5}
\newcommand{\IntrApLRmsCorTest}{2.9}
\newcommand{\IntrApRPeakGeoTest}{3.4}
\newcommand{\IntrApRPeakNCTest}{2.9}
\newcommand{\IntrApRPeakCorTest}{2.5}
\newcommand{\IntrApRRmsGeoTest}{7.2}
\newcommand{\IntrApRRmsNCTest}{5.2}
\newcommand{\IntrApRRmsCorTest}{4.3}
\newcommand{\IntrTpDPeakGeoTest}{7.8}
\newcommand{\IntrTpDPeakNCTest}{7.0}
\newcommand{\IntrTpDPeakCorTest}{7.2}
\newcommand{\IntrTpDRmsGeoTest}{7.6}
\newcommand{\IntrTpDRmsNCTest}{6.8}
\newcommand{\IntrTpDRmsCorTest}{6.6}
\newcommand{\IntrTpPPeakGeoTest}{6.3}
\newcommand{\IntrTpPPeakNCTest}{6.2}
\newcommand{\IntrTpPPeakCorTest}{6.2}
\newcommand{\IntrTpPRmsGeoTest}{7.1}
\newcommand{\IntrTpPRmsNCTest}{5.6}
\newcommand{\IntrTpPRmsCorTest}{5.6}
\newcommand{\IntrSolverAngleCorTest}{4.62}
\newcommand{\IntrSolverTpDPeakCorTest}{45.0}
\newcommand{\YarisDevTestAttnPerAxis}{8.96}
\newcommand{\YarisDevTestLossLone}{6.52}
\newcommand{\YarisDevTestLossHuber}{6.24}
\newcommand{\YarisDevTestLossEdge}{6.21}
\newcommand{\YarisDevTestLossFrameweight}{6.89}
\newcommand{\YarisDevTestLossRelLtwo}{6.62}
\newcommand{\YarisDevTestLossRelLtwoSeedB}{7.36}
\newcommand{\YarisDevTestGlobalMotion}{6.38}
\newcommand{\YarisDevTestGlobalMotionSeedB}{6.81}
\newcommand{\YarisDevTestRigidVehicle}{6.46}
\newcommand{\YarisDevTestRigidParts}{6.47}
\newcommand{\YarisDevTestContactSurface}{6.26}
\newcommand{\YarisDevTestContactWall}{6.68}
\newcommand{\YarisDevTestContactBoth}{6.52}
\newcommand{\YarisDevTestContactBandTen}{6.79}
\newcommand{\YarisDevTestStrideOne}{7.15}
\newcommand{\YarisDevTestStrideOneGeoAttn}{6.85}
\newcommand{\YarisDevTestContactBandTenSeedB}{6.95}
\newcommand{\YarisDevTestContactIterTwo}{6.75}
\newcommand{\YarisDevTestContactPenaltyEarly}{8.13}
\newcommand{\YarisDevTestContactPenaltyDiverged}{22.84}
\newcommand{\YarisDevTestExcessPenalty}{6.90}
\newcommand{\YarisDevTestContactExcessPenalty}{6.88}
\newcommand{\YarisDevTestControlFT}{6.555}
\newcommand{\YarisDevTestContactFT}{6.551}
\newcommand{\BenchYarisGeoRel}{8.40}
\newcommand{\BenchYarisGeoMatched}{8.09}
\newcommand{\BenchYarisDefNC}{6.75}
\newcommand{\BenchYarisDef}{6.62}
\newcommand{\BenchYarisTransolver}{12.38}
\newcommand{\BenchYarisTransolverWide}{12.34}
\newcommand{\BenchYarisTransolverLocal}{8.14}
\newcommand{\BenchYarisTransolverDefCor}{7.94}
\newcommand{\BenchYarisAccelGeoRel}{27.9}
\newcommand{\BenchYarisAccelDefNC}{13.9}
\newcommand{\BenchYarisAccelDef}{11.1}
\newcommand{\BenchYarisSpurDef}{1.0}
\newcommand{\PctBenchYarisLocalVsGeo}{20}
\newcommand{\PctBenchYarisTransolverLocalVsAlone}{34}
\newcommand{\PctBenchYarisTransolverDefCorVsAlone}{36}
\newcommand{\PctBenchYarisSpurTransolverDefCorVsLocal}{81}
\newcommand{\PctBenchYarisAccelDefVsGeo}{60}
\newcommand{\PctBenchYarisAccelTransolverLocal}{24}
\newcommand{\PctBenchYarisSpurTransolverLocal}{52}
\newcommand{\PctBenchYarisSpurCorVsLocal}{87}
\newcommand{\RatioBenchYarisSpurGeoDef}{27}
\newcommand{\RatioBenchYarisSpurGeoDefNC}{3.6}
\newcommand{\CostTCSeconds}{3.5}
\newcommand{\CostTCMemory}{131}
\newcommand{\CostARSeconds}{13.8}
\newcommand{\YarisCases}{20}
\newcommand{\YarisMeshM}{1.48}
\newcommand{\PosStdX}{1000}
\newcommand{\PosStdY}{527}
\newcommand{\PosStdZ}{323}
\newcommand{\LossWeightY}{3.6}
\newcommand{\LossWeightZ}{9.6}
\newcommand{\BallSmall}{50\times26\times16}
\newcommand{\BallLarge}{250\times132\times81}
\newcommand{\YarisTrainRMSEBound}{2.9}
\newcommand{\YarisCrushNodes}{230{,}475}
\newcommand{\NumComponents}{16}
\newcommand{\RoutingStateLatent}{245{,}760}
\newcommand{\FirstTimeTest}{5}
\newcommand{\GeoFirstTest}{2.41}
\newcommand{\CorFirstTest}{0.37}
\newcommand{\PctFirstDefVsGeoTest}{80}
\newcommand{\FirstRatioGeoCorTest}{6}
\newcommand{\PctGeoJitterTest}{31}
\newcommand{\PctDefJitterAbsTest}{1}
\newcommand{\AccelGeoRatioMinTest}{1.09}
\newcommand{\AccelGeoRatioMaxTest}{2.92}
\newcommand{\GeoAccelTest}{27.9}
\newcommand{\CorAccelTest}{11.1}
\newcommand{\CaseWinsCorTest}{10}
\newcommand{\CaseCountTest}{10}
\newcommand{\CaseMedianReductionCorTest}{25}
\newcommand{\DefLateTrShareTest}{25}
\newcommand{\CorLateTrShareTest}{26}
\newcommand{\LateFromMsTest}{105}
\newcommand{\LateToMsTest}{140}
\newcommand{\GeoCentroidTest}{3.15}
\newcommand{\DefCentroidTest}{3.22}
\newcommand{\YarisTranslationalShareTest}{32}
\newcommand{\DefFortyTwoTest}{6.56}
\newcommand{\DefCrossFortyTwoTest}{7.4}
\newcommand{\RoughRatioTest}{2.0}
\newcommand{\RoughRatioCorTest}{2.2}
\newcommand{\GeoRoughTest}{0.81}
\newcommand{\CorRoughTest}{0.36}
\newcommand{\DefRoughTest}{0.40}
\newcommand{\CompMinReductionCorTest}{10}
\newcommand{\CompMaxReductionCorTest}{43}
\newcommand{\GeoCrushTest}{12.10}
\newcommand{\CorCrushTest}{9.44}
\newcommand{\PctCrushCorVsGeoTest}{22}
\newcommand{\CaseEdgeGeoTest}{3.34}
\newcommand{\CaseEdgeCorTest}{0.64}
\newcommand{\CaseEdgeFirstRatioCorTest}{18}
\newcommand{\CaseTimeTest}{140}
\newcommand{\CaseIDTest}{5}
\newcommand{\NoiseEdgeGeoTest}{2.36}
\newcommand{\NoiseEdgeCorTest}{0.45}
\newcommand{\NoiseAccelGeoTest}{2.79}
\newcommand{\NoiseAccelCorTest}{1.11}
\newcommand{\NoiseGeoMinTest}{2.4}
\newcommand{\NoiseGeoMaxTest}{2.8}
\newcommand{\NoiseRatioMinTest}{5.2}
\newcommand{\NoiseRatioMaxTest}{6.4}
\newcommand{\FrameSpacingTest}{5}
\newcommand{\CorClampRMSETest}{6.617}
\newcommand{\CorNoClampWallTest}{45.4}
\newcommand{\CorDevMeanTest}{6.432}
\newcommand{\PctCorCrossVsDefTest}{86}
\newcommand{\NcMeanTest}{6.429}
\newcommand{\NcCrossVsBaseTest}{16}
\newcommand{\OrcMeanTest}{6.386}
\newcommand{\OrcGainVsCorTest}{0.05}
\newcommand{\OrcCrossTest}{3.4}
\newcommand{\WinAccelTest}{9.8}
\newcommand{\PairAccelTest}{9.1}
\newcommand{\PctPerFrameCorMinTest}{1.3}
\newcommand{\PctPerFrameCorMaxTest}{2.2}
\newcommand{\NcCorCrossFactorTest}{6}
\newcommand{\CorCentroidMaxDiffTest}{0.01}
\newcommand{\DefCentroidFortyTwoTest}{3.12}
\newcommand{\SymMeanTest}{6.431}
\newcommand{\SymCrossTest}{1.0}
\newcommand{\DefEnvFortyTwoTest}{133}
\newcommand{\CorDevCrossTest}{1.0}
\newcommand{\InNetCrossMinTest}{3.5}
\newcommand{\InNetCrossMaxTest}{4.7}
\newcommand{\InNetEnvMinTest}{100}
\newcommand{\InNetEnvMaxTest}{117}
\newcommand{\InNetWallCrossTest}{6.8}
\newcommand{\ExcessCtrlCrossTest}{4.8}
\newcommand{\ExcessCtrlEnvTest}{194}
\newcommand{\DefSeedSDTest}{0.23}
\newcommand{\PctYarisPhysicalVsPerAxisTest}{27}
\newcommand{\FirewallPeakTest}{164}
\newcommand{\FirewallGeoTest}{6.69}
\newcommand{\FirewallDefTest}{5.04}
\newcommand{\FirewallCorTest}{4.81}
\newcommand{\PctFirewallCorVsGeoTest}{28}

\hypersetup{pdftitle={DeFormer: Deformation Transformers with Contact-Aware Local Corrections for Full-Vehicle Crash Simulation}}
\hypersetup{pdfauthor={Mohammad Amin Nabian, Albert Matveev, Mohammadmehdi Ataei, Rishikesh Ranade, Abouzar Ghasemi, Ira Shokar, David Wheater, Shamal Thakar, Todd McDevitt, Sanjay Choudhry}}
\title{\DeFormer{}: Deformation Transformers with Contact-Aware\\Local Corrections for Full-Vehicle Crash Simulation}
\newcommand{\authorname}[1]{{\fontsize{10.5}{12}\selectfont #1}}
\newcommand{\authoraff}[1]{{\small #1}}
\author{\setlength{\tabcolsep}{7pt}%
  \begin{tabular}[t]{@{}ccccc@{}}
    \authorname{Mohammad Amin Nabian} & \authorname{Albert Matveev} & \authorname{Mohammadmehdi Ataei} & \authorname{Rishikesh Ranade} & \authorname{Abouzar Ghasemi} \\[1pt]
    \authoraff{NVIDIA} & \authoraff{PhysicsX} & \authoraff{NVIDIA} & \authoraff{NVIDIA} & \authoraff{NVIDIA} \\[9pt]
    \authorname{Ira Shokar} & \authorname{David Wheater} & \authorname{Shamal Thakar} & \authorname{Todd McDevitt} & \authorname{Sanjay Choudhry} \\[1pt]
    \authoraff{NVIDIA} & \authoraff{PhysicsX} & \authoraff{PhysicsX} & \authoraff{NVIDIA} & \authoraff{NVIDIA}
  \end{tabular}}
\date{}

\begin{document}

\makeatletter
\twocolumn[\@maketitle
  \begin{center}
    \begin{minipage}{\textwidth}
  \centering
  \includegraphics[width=1.00\linewidth]{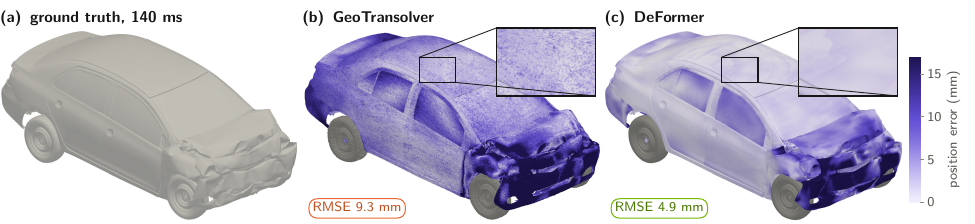}
  \captionof{figure}{\DeFormer{} reduces position error and local surface noise on the case shown. \YarisData{} test case~\CaseIDTest{} at $\CaseTimeTest\ms$: (a) ground truth; (b) GeoTransolver; (c) \DeFormer{}. Violet shows nodal position error in millimeters; badges give the root mean square error (RMSE) over all nodes at this frame. Insets enlarge the same roof patch. Figure~\ref{fig:comparison}b shows every test case.}
  \label{fig:overview}

    \end{minipage}
  \end{center}
  \vskip 0.5em]
\makeatother

\begin{abstract}%
Crashworthiness analysis relies on repeated finite-element impact simulations to evaluate how vehicle designs protect occupants, making fast AI surrogates valuable for design exploration. We study time-conditional prediction, which maps an undeformed mesh, its nodal features, and a query time directly to a deformed shape. Although GeoTransolver achieves state-of-the-art accuracy on industrial crash benchmarks, its time-conditional predictions exhibit local surface noise, temporally inconsistent motion, and shells passing through one another. \DeFormer{} addresses these gaps with a predictor that wraps GeoTransolver's unchanged global stage in neighborhood attention, followed by an optional corrector operating on contacts detected on the predicted shape. Under a shared evaluation protocol on the fixed-mesh thickness dataset \YarisData{}, the predictor lowers test position error relative to GeoTransolver by \PctBenchYarisLocalVsGeo\%. The predictor accounts for most of the accuracy gain, whereas a matched-corrector control shows that contact edges chiefly suppress spurious shell crossings.
\end{abstract}

\section{Introduction}
\label{sec:intro}

Crash simulation is central to designing vehicle structures that protect occupants during an impact~\citep{huang2002crash}. Engineers iterate over sheet-metal thicknesses, materials, and geometry, checking each variant with an explicit finite-element (FE) simulation~\citep{duddeck2008multidisciplinary,fang2017crashworthiness}; the UPSCALE consortium estimated that crashworthiness accounts for roughly \PctCrashAutomotiveHPC\% of automotive high-performance computing (HPC) usage~\citep{upscale2023cordis}. Fast AI surrogates that predict deformation in seconds can widen this design search, provided they accurately capture the quantities engineers inspect: energy-absorbing folds, cabin intrusion, deceleration pulses, and contact between shell elements (thin-walled mesh cells used to model sheet-metal folding; Figure~\ref{fig:overview}).

We study \emph{time-conditional} prediction, which maps an undeformed \emph{reference configuration}, nodal design features such as shell thickness, and a query time directly to the deformed mesh at that time. Because frames are predicted independently rather than rolled out autoregressively, queries execute in parallel, errors do not compound over time, and training avoids backpropagation through time. The trade-off is that fine folds must be inferred from the reference mesh alone, and at inference no prior deformed state is available for contact detection.

In a recent industrial crash benchmark~\citep{akhare2026crash}, GeoTransolver with FLARE attention~\citep{adams2026geotransolver,puri2026flare} achieved the lowest trajectory error, outperforming Transolver and the original GeoTransolver; we adopt it as our primary baseline under time-conditional prediction. In this architecture, every node writes its hidden features (\emph{latents}) to shared global summaries and decodes an update from them, a mechanism we call \emph{latent routing}. Because the global stage never compares neighboring latents directly, even though folding and contact depend on relative motion, its time-conditional predictions show local surface noise, temporally inconsistent motion, and spurious shell crossings (Section~\ref{sec:gaps}; Figures~\ref{fig:overview} and~\ref{fig:motivation}).

\DeFormer{} addresses these gaps with a two-part prediction--correction design (Figure~\ref{fig:arch}). First, the \DeFormerNC{} keeps GeoTransolver's global stage unchanged and wraps it in a neighborhood-attention \emph{local encoder} and a \emph{two-stage local decoder} that predicts and refines the deformed shape. Second, an optional \emph{corrector} trained separately on the frozen predictor exchanges messages over mesh edges and contact edges detected on the predicted shape (Appendix~\ref{app:related-work} compares this design with prior hybrid and contact models).

We evaluate all models on the fixed-mesh thickness dataset \YarisData{} under a shared protocol fixed prior to test scoring. Parameter-matched GeoTransolver baselines test whether added capacity explains the predictor's gains (Table~\ref{tab:main}), matched correctors with and without contact edges isolate the role of contact, and attaching the local stages to Transolver tests backbone generality. Our contributions are:
\begin{itemize}\setlength\itemsep{1pt}
  \item \textbf{Structural analysis.} We characterize latent routing as a node-wise function of a fixed-size shared state (Proposition~\ref{prop:rank}) and link its lack of local averaging to the observed spatial and temporal noise patterns (Appendix~\ref{app:noise}).
  \item \textbf{Prediction--correction architecture.} We wrap an unchanged global stage in neighborhood attention and detect node--facet contact on its predicted shape (Figure~\ref{fig:arch}), supported by a fused kernel for full-resolution training (Appendix~\ref{app:implementation}).
  \item \textbf{Controlled test evidence.} The predictor cuts test position RMSE by \PctBenchYarisLocalVsGeo\% on \YarisData{} and improves Transolver by \PctBenchYarisTransolverLocalVsAlone\% (Table~\ref{tab:main}), while matched controls show that contact edges primarily eliminate spurious shell crossings (Table~\ref{tab:contact}).
\end{itemize}

\section{Problem and gaps}
\label{sec:background}

\subsection{Time-conditional crash prediction}
\label{sec:setting}

Each case is an FE crash simulation of one design variant. Given reference nodal positions $X^0$, nodal design features $\theta$ (such as shell thickness), and a query time $t_n$, we predict nodal positions $\hat X^n$ directly via
\begin{equation}
  \mathcal{F}:\ \big(X^0,\ \theta,\ t_n\big)\ \mapsto\ \hat X^n,\qquad n=1,\dots,T,
  \label{eq:tc}
\end{equation}
trained on independent (case, frame) pairs, where the frame count $T$ may vary across cases (full notation in Appendix~\ref{app:data}; an autoregressive variant using the same blocks is compared in Appendix~\ref{app:abl-ar}).

\subsection{Latent routing and local interactions}
\label{sec:why-local}

Both GeoTransolver (with FLARE or slice attention) and Transolver exchange information across nodes exclusively through shared global summaries (Appendix~\ref{app:related-work}). In each head, all $N$ nodes are compressed into $M \ll N$ summary tokens $\bm\zeta_m$, and node $i$ decodes its update as $\bm y_i = \varphi(\bm\nu_i) + \sum_{m=1}^{M}\pi_m(\bm\nu_i)\,\bm\zeta_m$, where both the cross-attention term $\varphi$ and the decoding weights $\pi_m$ depend only on node $i$'s own normalized latent $\bm\nu_i$ and shared context. Proposition~\ref{prop:rank} extends this interaction structure across an entire stage of blocks (formal statement and proof in Appendix~\ref{app:proofs}).

\begin{proposition}[Latent routing is pointwise up to a shared state]
\label{prop:rank}
In GeoTransolver with slice attention or FLARE attention, or in Transolver, each node's output over a stage is a function of its own input and a state shared by all nodes. The state's size does not grow with the number of nodes $N$.
\end{proposition}

Proposition~\ref{prop:rank} constrains interaction structure rather than expressivity: it does not bound what the stage can represent, but means no node latent is ever compared directly with its neighbors' latents.

\subsection{Three gaps on a full-vehicle crash}
\label{sec:gaps}

\begin{figure*}[t]
  \centering
  \includegraphics[width=\linewidth]{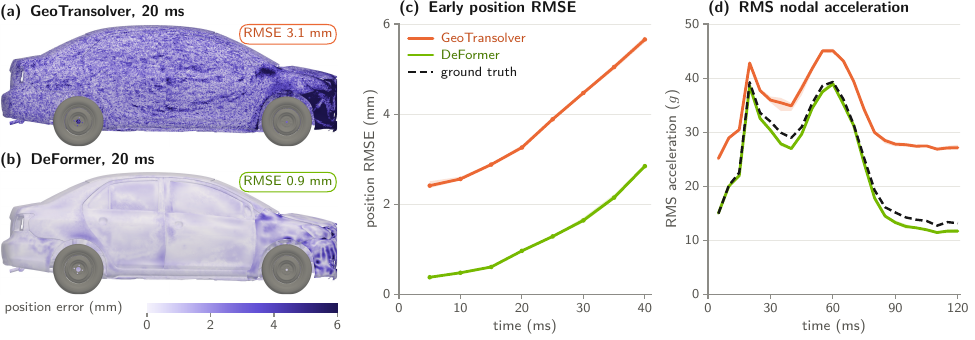}
  \caption{GeoTransolver shows early position error and excess nodal acceleration on the \YarisData{} test cases. (a, b) Position error on test case~\CaseIDTest{}, at the early time shown, drawn on the ground-truth shape. (c) Early-time position RMSE; (d) root mean square (RMS) nodal acceleration from second position differences at $\FrameSpacingTest\ms$ spacing. Lines average the training seeds in Table~\ref{tab:main}; shading gives their range, and the dashed line is ground truth. \DeFormer{} includes its corrector.}
  \label{fig:motivation}
\end{figure*}

\paragraph{Local noise.}
GeoTransolver's position error fluctuates over a few mesh cells rather than varying smoothly across components, visible in the roof inset of Figure~\ref{fig:overview} and the early-frame error maps of Figure~\ref{fig:motivation}a--b. By the first predicted frame ($\FirstTimeTest\ms$ into the impact), its test position RMSE already reaches $\GeoFirstTest\mm$ (panel c), showing substantial error before major folding develops (spatial, temporal, and component breakdowns in Appendix~\ref{app:symptoms}).

\paragraph{Temporally inconsistent motion.}
Predicting frames independently does not enforce smooth trajectories. Nodal accelerations computed from second differences of GeoTransolver's predicted positions have a root mean square (RMS) magnitude \PctGeoJitterTest\% above ground truth (Figure~\ref{fig:motivation}d). Both spatially rough error and excess acceleration match the signature of prediction error that is uncorrelated across nodes and frames; Appendix~\ref{app:noise} bounds its scale across first-frame error, mesh-edge differences, and acceleration error.

\paragraph{Spurious shell crossings.}
A predicted node can cross to the opposite side of a shell surface relative to its reference position when the simulated node does not (a \emph{spurious shell crossing}), or fail to reproduce a ground-truth crossing (Table~\ref{tab:diagnostics}). Because independent-frame prediction has no deformed state before inference to check for contact, resolving these crossings motivates searching the predicted shape directly (Section~\ref{sec:experiments}; geometric test in Appendix~\ref{app:penetration}).

\section{\DeFormer{}}
\label{sec:deformer}

\begin{figure*}[t]
  \centering
  \resizebox{\linewidth}{!}{\input{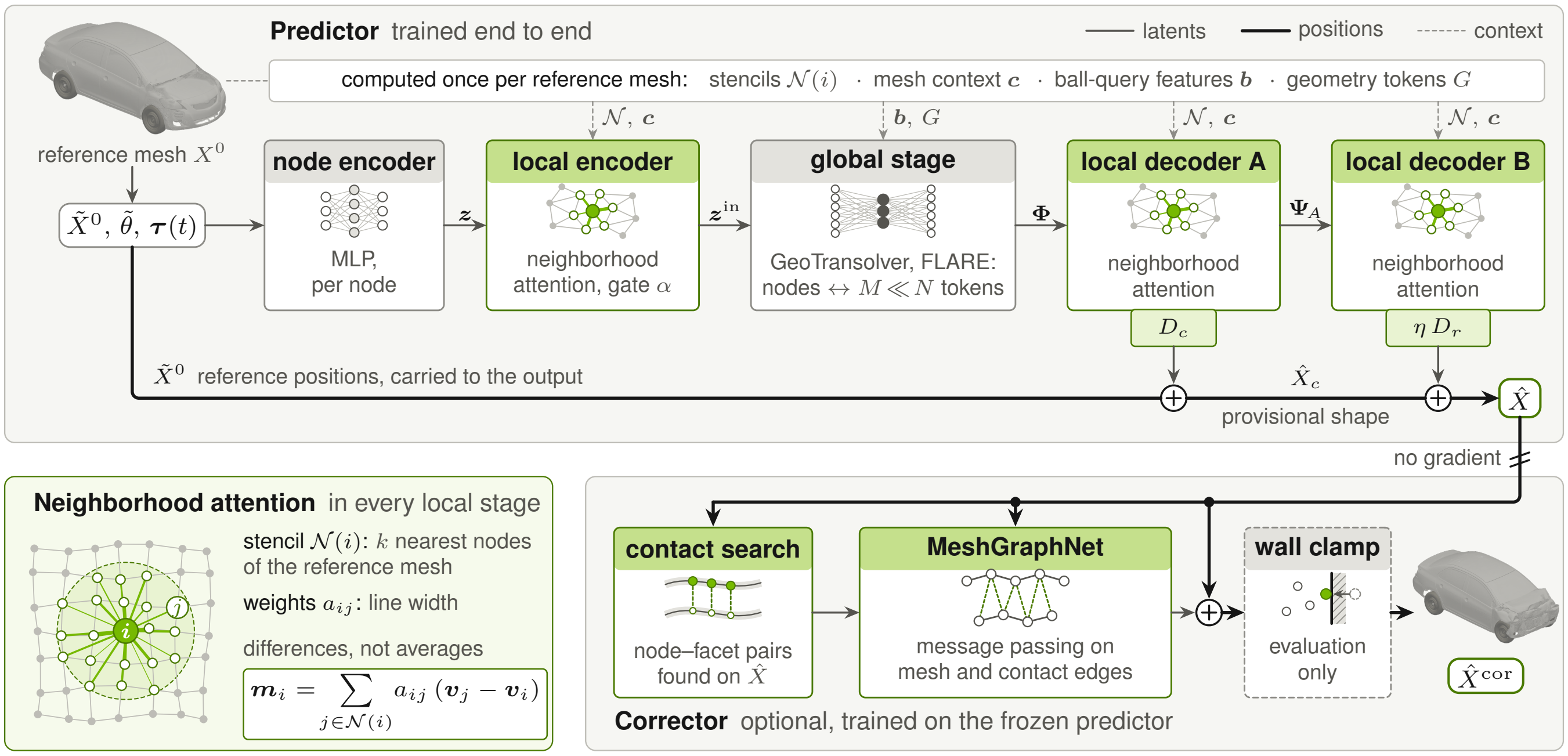}}
  \caption{\DeFormer{} predicts from a point cloud using fixed reference stencils, then optionally corrects the shape on a graph containing mesh edges and contact edges found on that prediction. Green marks additions to the unchanged GeoTransolver global stage (gray). Thin lines carry latents; thick lines carry positions, from reference to provisional to refined shape. Dashed arrows carry reference-mesh context; the dashed wall clamp acts at evaluation only. The inset shows weighted feature differences within fixed reference stencils. Tildes indicate standardized inputs; $\tcode(t)$ encodes query time. Appendix~\ref{app:backbone} defines the decoder symbols; Appendix~\ref{app:operators} gives the attention equation.}
  \label{fig:arch}
\end{figure*}

\DeFormer{} pairs local neighborhood processing around an unchanged global stage with an optional contact-aware corrector (Figure~\ref{fig:arch}). The \DeFormerNC{} operates on reference positions and nodal features as a point cloud using fixed reference stencils to predict the deformed shape at time $t$. A separately trained corrector then refines these positions over a graph of mesh edges and contact edges detected on the predicted shape, followed at evaluation by a parameter-free rigid-wall clamp.

\subsection{The predictor}
\label{sec:architecture}

\paragraph{Inputs.}
We keep GeoTransolver's FLARE global stage and Fourier time embedding $\tcode(t)$ unchanged, with tildes denoting quantities standardized using training-set statistics (Appendix~\ref{app:backbone}). Design parameters are encoded as nodal thickness features rather than a fixed dataset-specific vector, allowing the same input representation across meshes and component layouts.

\paragraph{Reference stencils.}
Each node $i$ is assigned a fixed \emph{stencil} $\Nk(i)$ consisting of itself and its $k=32$ nearest neighbors in the reference configuration (Appendix~\ref{app:operators}). Fixing neighborhoods in material coordinates keeps adjacent nodes paired throughout large folding. Selecting neighbors by Euclidean distance treats the mesh as a point cloud with no connectivity required; geodesic distance along mesh edges is also supported and compared in Appendix~\ref{app:abl-design}.

\paragraph{Neighborhood attention.}
Because shell folding depends on relative motion, each local attention head aggregates feature differences, rather than raw neighbor features, over $\Nk(i)$:
\begin{equation}
  \bm m_i=\sum_{j\in\Nk(i)}a_{ij}\,(\bm v_j-\bm v_i),
  \label{eq:local-message}
\end{equation}
where $\bm v_i$ is node $i$'s value vector and attention weights $a_{ij}$ sum to unity over $\Nk(i)$. Logits combine scaled dot-product similarity with a learned bias from the standardized reference offset $\tilde{\pos}_j^0-\tilde{\pos}_i^0$ and its length, and a residual MLP updates each node latent from the normalized latent, $\bm m_i$, weighted edge encodings, and attention log-sum-exp (Appendix~\ref{app:operators}). Uniform features yield a zero message, giving every local layer direct neighbor comparisons that can both capture relative deformation and average node-level noise (Appendix~\ref{app:noise}).

\paragraph{Local encoder.}
A single neighborhood-attention layer sits before the global stage so that routed latents already encode local neighborhoods. Its residual update is scaled by a gate initialized to zero, making the encoder start as the identity map. Each local layer is also conditioned on a time-independent reference-mesh context through zero-initialized feature-wise affine (FiLM) adapters~\citep{perez2018film} (Appendix~\ref{app:backbone}).

\paragraph{Two-stage local decoder.}
After the global stage, two independent neighborhood-attention layers decode the displacement in two stages. Stage~A processes the global stage's output to produce features $\bm\Psi_A$ and a provisional shape $\hat{\tilde X}_c$; Stage~B takes $\bm\Psi_A$ as input, produces features $\bm\Psi_B$, and adds a gated refinement:
\begin{equation}
  \begin{aligned}
    \hat{\tilde X}_c&=\tilde X^0+D_c(\bm\Psi_A),\\
    \hat{\tilde X}&=\hat{\tilde X}_c+\eta\,D_r(\bm\Psi_B),
  \end{aligned}
  \label{eq:shape-updates}
\end{equation}
where $D_c$ and $D_r$ are node-wise displacement heads with zero-initialized output layers (so training starts at the reference shape) and $\eta$ is a learned gate. Predictions are mapped back to physical coordinates via $\hat X=\bm\mu+\bm\sigma\odot\hat{\tilde X}$ using the per-axis training mean $\bm\mu$ and standard deviation $\bm\sigma$. Both $\hat X$ and $\hat X_c$ are supervised with physical-space squared position error (auxiliary weight $\lambda=0.1$; Appendix~\ref{app:training}), weighting the three physical axes equally.

\subsection{Contact on a predicted shape}
\label{sec:contact}

\begin{figure*}[t]
  \centering
  \resizebox{\linewidth}{!}{\input{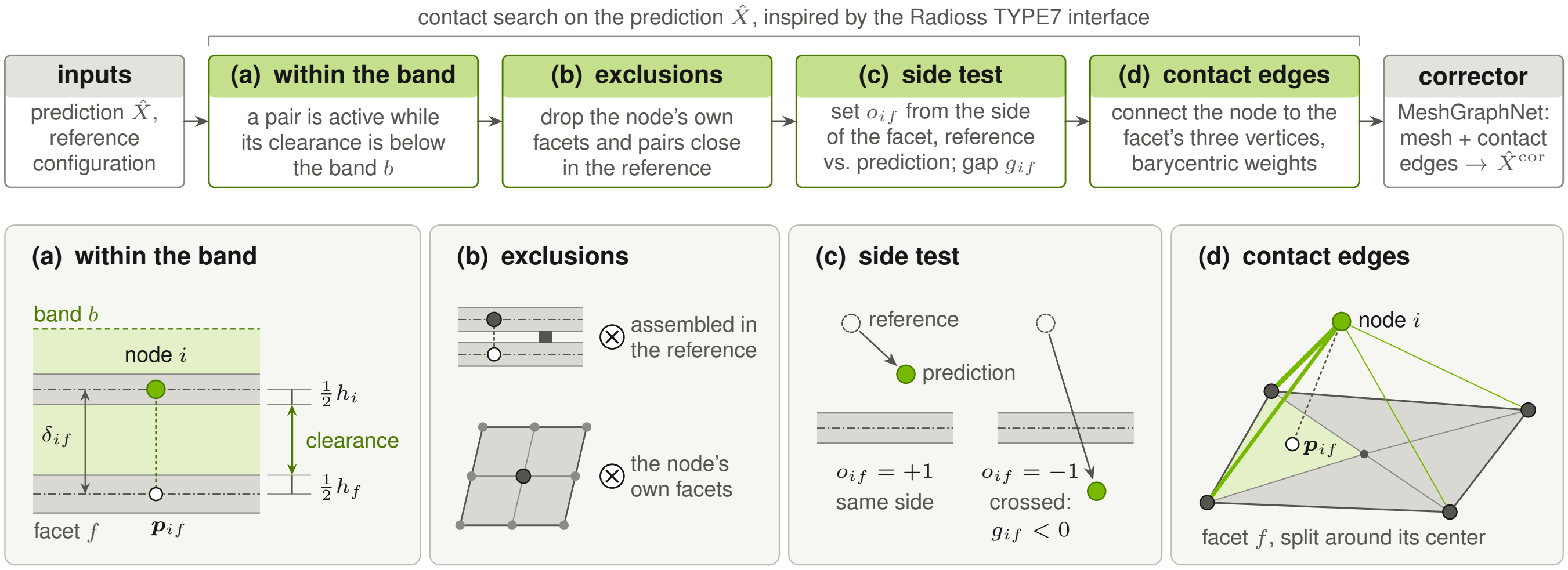}}
  \caption{Contact search on the predicted shape, and the corrector that uses its pairs. Top: the steps in order, from the prediction $\hat X$ and the reference configuration to the corrector's contact edges. Bottom: one panel per step. (a) Clearance subtracts the shell half-thicknesses from the node-to-surface distance $\delta_{if}$; a pair is active while its clearance is below the band $b$. (b) A node's own facets, and pairs already assembled nearby in the reference configuration, are dropped. (c) The reference side tells a crossed surface ($o_{if}=-1$, negative gap $g_{if}$) from an approach to its far side ($o_{if}=+1$). (d) Facets are split around their center, and an active pair becomes edges from the node to the facet's vertices, weighted by their barycentric coordinates (line width). Appendix~\ref{app:contact-search} defines the symbols.}
  \label{fig:contact}
\end{figure*}

Because contact depends on deformed surface geometry, we run a node--facet search inspired by Radioss TYPE7~\citep{radioss_type7} on the physical prediction $\hat X$ (Figure~\ref{fig:contact}). Quad facets are split into planar triangles around their centers; a node--facet pair is active when its thickness-adjusted clearance falls below $b=5\mm$ (panel a), excluding a node's own facets and surfaces within $10\mm$ in the reference assembly (panel b). Comparing which side of the facet's mid-surface the node occupies in $\hat X$ versus $X^0$ separates shell crossings ($o_{if}=-1$) from far-side approaches ($o_{if}=+1$, panel c). Active pairs form barycentrically weighted contact edges between the node and facet vertices (panel d; details in Appendices~\ref{app:contact-search} and~\ref{app:penetration}).

\subsection{Corrector and wall clamp}
\label{sec:corrector}

We train an optional MeshGraphNet corrector $\mathcal G$~\citep{pfaff2021meshgraphnets} (or a scalable partitioned variant such as X-MeshGraphNet~\citep{nabian2024xmeshgraphnet} for larger graphs) on the frozen predictor's output. Let $U_{\mathrm{cor}}$ concatenate standardized reference positions, nodal features, the time embedding, and standardized predicted displacements $\hat{\tilde X}-\tilde X^0$. The residual correction is
\begin{equation}
  \begin{aligned}
    \hat{\tilde X}^{\mathrm{cor}}=\hat{\tilde X}+\mathcal G\big(&U_{\mathrm{cor}};\ E_{\mathrm{mesh}}(\hat{\tilde X}),\\
    &E_{\mathrm{contact}}(\hat X)\big),
  \end{aligned}
  \label{eq:residual-correction}
\end{equation}
where mesh edges $E_{\mathrm{mesh}}$ encode local stretching and folding and contact edges $E_{\mathrm{contact}}$ link nearby surfaces found on $\hat X$. Zero-initializing the output layer ensures the corrector starts from the predictor's shape, and training minimizes physical-space position loss against ground truth (Appendix~\ref{app:corrector-arch}).

At evaluation, corrected positions are converted to physical coordinates and clamped to the permitted side of the rigid wall by capping the impact-axis coordinate at the wall plane. This parameter-free step leaves admissible nodes unchanged, cannot increase position error for nodes whose ground truth lies on the admissible side, and could be applied to any model; Appendix~\ref{app:contact-controls} isolates its effect from shell-contact correction.

\section{Dataset and protocol}
\label{sec:experiments}\label{sec:datasets}

\begin{table}[!t]
  \centering\small
  \caption{\DeFormer{} improves test position accuracy over released and parameter-matched baselines. Position RMSE (mm), mean\,{\scriptsize$\pm$\,s.d.} over training seeds. Bold marks the lowest mean RMSE within a comparison block. All models use the physical-space loss (Appendix~\ref{app:training}). Params. gives the parameter count of the instantiated model; \DeFormer{} includes one corrector per predictor seed, and ``local stages and head'' denotes the local encoder and two-stage local decoder.}
  \label{tab:main}

\begingroup
\setlength{\tabcolsep}{3pt}
\begin{tabular}{@{}>{\raggedright\arraybackslash}m{.36\columnwidth}rc@{}}
\toprule
Model & Params. & \YarisData{} \\
\midrule
\GeoFLARE{}, as released & \ParamsGeoflareTCM & 8.40\,{\footnotesize$\pm$\,0.30} \\
\GeoFLARE{}, parameter-matched & \ParamsGeoMatchedM & 8.09\,{\footnotesize$\pm$\,0.25} \\
\DeFormerNC{} & \YarisParamsM & 6.75\,{\footnotesize$\pm$\,0.23} \\
\DeFormer{} & \ParamsDeFormerM & \textbf{6.62}\,{\footnotesize$\pm$\,0.23} \\
\midrule
\multicolumn{3}{@{}l}{\emph{Transfer to Transolver}} \\
Transolver, as released & \ParamsTransolverM & 12.38\,{\footnotesize$\pm$\,0.06} \\
Transolver, width \MatchedWidth & \ParamsTransolverWideM & 12.34\,{\footnotesize$\pm$\,0.08} \\
Transolver + local stages and head & \ParamsTransolverDefM & 8.14\,{\footnotesize$\pm$\,0.11} \\
Transolver + local stages, head and corrector & \ParamsTransolverDefCorM & \textbf{7.94}\,{\footnotesize$\pm$\,0.11} \\
\bottomrule
\end{tabular}
\endgroup

\end{table}

\begin{table*}[!t]
  \centering\small
  \caption{The predictor and corrector reduce acceleration error and spurious crossings on the test cases. Records and seed aggregation match Table~\ref{tab:main}. Bold marks the lowest mean in each metric within each comparison block, including ties. Acceleration error: $g$; shell/wall crossing rates: per $10^5$ node-frames; missed crossings: \% of ground-truth crossings. Corrector-equipped models use the wall clamp. None of these models was trained with a penetration loss.}
  \label{tab:diagnostics}
  \fitwidth{

\begin{tabular}{@{}lcccc@{}}
\toprule
Model & Accel.\ error (g) & Spurious crossings & Missed crossings (\%) & Wall crossings \\
\midrule
\multicolumn{5}{@{}l}{\emph{\YarisData{}}} \\
\GeoFLARE{}, as released & 27.9\,{\scriptsize$\pm$\,0.2} & 27.6\,{\scriptsize$\pm$\,3.6} & 74\,{\scriptsize$\pm$\,5} & 90.3\,{\scriptsize$\pm$\,10.7} \\
\GeoFLARE{}, parameter-matched & 27.0\,{\scriptsize$\pm$\,0.9} & 24.0\,{\scriptsize$\pm$\,2.5} & 70\,{\scriptsize$\pm$\,4} & 82.3\,{\scriptsize$\pm$\,5.3} \\
\DeFormerNC{} & 13.9\,{\scriptsize$\pm$\,0.1} & 7.7\,{\scriptsize$\pm$\,0.4} & 37\,{\scriptsize$\pm$\,3} & 43.2\,{\scriptsize$\pm$\,1.6} \\
\DeFormer{} & \textbf{11.1}\,{\scriptsize$\pm$\,0.1} & \textbf{1.0}\,{\scriptsize$\pm$\,0.1} & \textbf{19}\,{\scriptsize$\pm$\,3} & \textbf{0.0}\,{\scriptsize$\pm$\,0.0} \\
\midrule
\multicolumn{5}{@{}l}{\emph{Transfer to Transolver (\YarisData{})}} \\
Transolver, as released & 21.1\,{\scriptsize$\pm$\,0.1} & 32.5\,{\scriptsize$\pm$\,1.2} & 85\,{\scriptsize$\pm$\,1} & 93.2\,{\scriptsize$\pm$\,10.3} \\
Transolver, width \MatchedWidth & 21.6\,{\scriptsize$\pm$\,0.3} & 32.0\,{\scriptsize$\pm$\,1.7} & 84\,{\scriptsize$\pm$\,1} & 101.4\,{\scriptsize$\pm$\,15.9} \\
Transolver + local stages and head & 16.0\,{\scriptsize$\pm$\,0.1} & 15.5\,{\scriptsize$\pm$\,0.7} & 63\,{\scriptsize$\pm$\,4} & 53.5\,{\scriptsize$\pm$\,6.9} \\
Transolver + local stages, head and corrector & \textbf{13.7}\,{\scriptsize$\pm$\,0.1} & \textbf{2.9}\,{\scriptsize$\pm$\,0.2} & \textbf{45}\,{\scriptsize$\pm$\,5} & \textbf{0.0}\,{\scriptsize$\pm$\,0.0} \\
\bottomrule
\end{tabular}
}
\end{table*}

\paragraph{Dataset.}
We evaluate frontal rigid-wall impacts at full mesh resolution on the fixed-mesh thickness dataset \YarisData{} (Table~\ref{tab:datasets}): \YarisSims{} cases that vary eight component shell thicknesses, with \YarisKeptNodes{} kept nodes from the public Toyota Yaris model. Splits, masks, instrumentation, and training cost are detailed in Appendices~\ref{app:data} and~\ref{app:implementation}.

\paragraph{Compared models.}
GeoTransolver uses the same global stage and time embedding as the \DeFormerNC{}, with a node-wise displacement head. We evaluate both its released configuration and a widened configuration matched to the predictor's parameter count. We also test released and widened Transolver alongside variants equipped with the local encoder and two-stage local decoder (without FiLM adapters, as Transolver has no geometry context; Appendix~\ref{app:other-backbones}), with and without a corrector.

\paragraph{Training and evaluation.}
We fixed the training and evaluation protocol before scoring any test case; validation cases served solely for design choices, and all main-text metrics are on the test split. Predictors and baselines share the data pipeline, physical-space position loss, optimizer, schedule, precision, batch size, and epoch budget (Appendix~\ref{app:training}). Final-epoch checkpoints are scored over every test case, future frame, and kept node without early stopping or checkpoint selection; tables report mean and standard deviation across independent seeds.

\paragraph{Position and motion.}
Position RMSE (mm) pools squared nodal errors over kept nodes, future frames, and test cases before taking the square root. Acceleration error measures temporal consistency as the pooled RMS difference between predicted and ground-truth nodal accelerations (in $g$) computed via second position differences (Appendix~\ref{app:definitions}), distinct from the raw acceleration magnitudes in Figure~\ref{fig:motivation}d and the filtered crash pulse below.

\paragraph{Geometric diagnostics.}
Applying the same node--facet crossing test to predictions and ground truth yields \emph{spurious crossings} (present only in the prediction) and \emph{missed crossings} (present only in ground truth), reported alongside rigid-wall crossings per $10^5$ node-frames in Table~\ref{tab:diagnostics}. These endpoint geometric checks do not measure contact forces or inter-frame trajectories (Appendix~\ref{app:penetration}).

\paragraph{Engineering metrics.}
We evaluate crash pulse and cabin intrusion using identical processing for predictions and ground truth, including pre-filtering that also smooths the true pulse (Appendix~\ref{app:vehicle-metrics}). The pulse is deceleration at the left rear-seat accelerometer, from which we extract peak deceleration, peak time, velocity change, time to zero velocity, dynamic crush after wall contact, and Euro NCAP's occupant load criterion (OLC). Cabin intrusion tracks A-pillar and toe-pan displacement relative to a rigid frame fitted to each trajectory's rear floor (Table~\ref{tab:vehicle-metrics}).

\section{Results}
\label{sec:results}

\subsection{Test prediction accuracy}
\label{sec:results-main}

\begin{figure*}[!t]
  \centering
  \includegraphics[width=\linewidth]{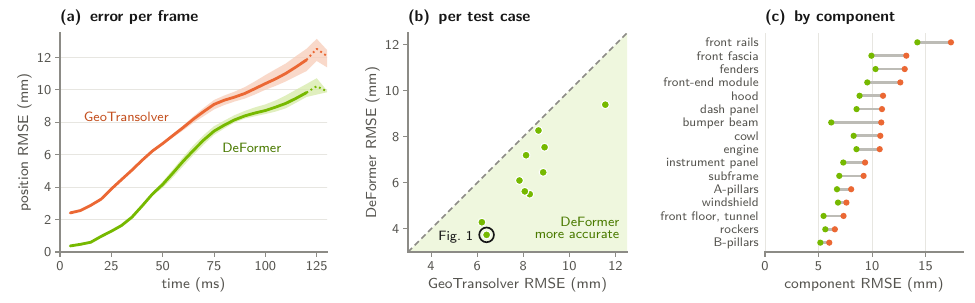}
  \caption{\DeFormer{} improves test accuracy across frames, cases and components on \YarisData{}. Orange: GeoTransolver; green: \DeFormer{}. (a) Position RMSE per frame, seed means and ranges; dotted lines indicate fewer than \CaseCountTest{} cases reach that frame. (b) Per-case seed means; points below the diagonal favor \DeFormer{}. The ring marks test case~\CaseIDTest{}, shown in Figures~\ref{fig:overview}, \ref{fig:motivation}a--b and~\ref{fig:case-components}. Case numbering follows the split manifest's name order. (c) Component RMSE, seed means.}
  \label{fig:comparison}
\end{figure*}

\begin{figure*}[!t]
  \centering
  \includegraphics[width=\linewidth]{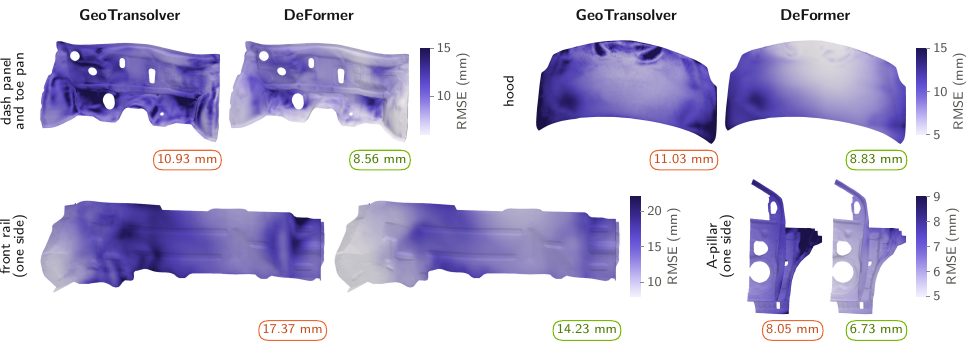}
  \caption{\DeFormer{} lowers component errors on the \YarisData{} test cases. Pairs show per-node position RMSE over test cases and frames, averaged over training seeds and drawn on reference geometry: GeoTransolver left, \DeFormer{} right. Each component has its own color scale. Badges give group RMSE, including both vehicle sides. Views: dash panel/toe pan from the cabin; right rail and A-pillar from outside; hood from above. Figure~\ref{fig:case-components} in Appendix~\ref{app:additional} shows deformed shapes.}
  \label{fig:components}
\end{figure*}

\begin{table}[!b]
  \centering\footnotesize
  \caption{Crash-pulse and cabin-intrusion errors on the \YarisData{} test cases for released GeoTransolver, \DeFormerNC{}, and \DeFormer{} (one trained model per column). Values are test-case means; scalar pulse metrics report absolute errors. Intrusion gives peak-resultant error / RMS trajectory error (mm), using each prediction's fitted rear-floor frame. Bold marks the lowest displayed error for each metric, comparing intrusion peak and RMS separately and including ties.}
  \label{tab:vehicle-metrics}
  \fitwidth{\setlength{\tabcolsep}{3.5pt}\begin{tabular}{@{}lccc@{}}
    \toprule
    & GeoTransolver & Predictor & \DeFormer{} \\
    \midrule
    \emph{Crash pulse} & & & \\
    Peak deceleration (g) & \PulsePeakGeoTest & \textbf{\PulsePeakNCTest} & \PulsePeakCorTest \\
    Time of the peak (ms) & \PulseTimeGeoTest & \PulseTimeNCTest & \textbf{\PulseTimeCorTest} \\
    OLC (g) & \PulseOlcGeoTest & \textbf{\PulseOlcNCTest} & \PulseOlcCorTest \\
    Dynamic crush (mm) & \textbf{\PulseCrushGeoTest} & \PulseCrushNCTest & \PulseCrushCorTest \\
    Velocity change ($\mathrm{m\,s^{-1}}$) & \PulseDvGeoTest & \textbf{\PulseDvNCTest} & \textbf{\PulseDvCorTest} \\
    Time to zero velocity (ms) & \PulseZeroGeoTest & \textbf{\PulseZeroNCTest} & \textbf{\PulseZeroCorTest} \\
    Waveform, relative $L_2$ & \PulseWaveGeoTest & \textbf{\PulseWaveNCTest} & \textbf{\PulseWaveCorTest} \\
    \midrule
    \emph{Intrusion, peak / RMS (mm)} & & & \\
    A-pillar, left & \IntrApLPeakGeoTest{} / \IntrApLRmsGeoTest & \IntrApLPeakNCTest{} / \IntrApLRmsNCTest & \textbf{\IntrApLPeakCorTest{}} / \textbf{\IntrApLRmsCorTest} \\
    A-pillar, right & \IntrApRPeakGeoTest{} / \IntrApRRmsGeoTest & \IntrApRPeakNCTest{} / \IntrApRRmsNCTest & \textbf{\IntrApRPeakCorTest{}} / \textbf{\IntrApRRmsCorTest} \\
    Toe pan, driver & \IntrTpDPeakGeoTest{} / \IntrTpDRmsGeoTest & \textbf{\IntrTpDPeakNCTest{}} / \IntrTpDRmsNCTest & \IntrTpDPeakCorTest{} / \textbf{\IntrTpDRmsCorTest} \\
    Toe pan, passenger & \IntrTpPPeakGeoTest{} / \IntrTpPRmsGeoTest & \textbf{\IntrTpPPeakNCTest{}} / \textbf{\IntrTpPRmsNCTest} & \textbf{\IntrTpPPeakCorTest{}} / \textbf{\IntrTpPRmsCorTest} \\
    Max frame-angle error (deg) & \IntrAngleGeoTest & \IntrAngleNCTest & \textbf{\IntrAngleCorTest} \\
    \bottomrule
  \end{tabular}}
\end{table}

On \YarisData{}, the \DeFormerNC{} reduces test position RMSE by \PctBenchYarisLocalVsGeo\% relative to released GeoTransolver, from $\BenchYarisGeoRel$ to $\BenchYarisDefNC\mm$ (Table~\ref{tab:main}). Matching the predictor's parameter count by widening GeoTransolver closes little of the gap ($\BenchYarisGeoMatched\mm$), showing that added capacity alone does not explain the improvement. The corrector adds a smaller gain on every seed (to $\BenchYarisDef\mm$), so most of the position-accuracy benefit comes from the predictor itself. Figure~\ref{fig:comparison} shows that \DeFormer{} improves on GeoTransolver across frames, test cases, and structural components.

\subsection{Local noise and motion}
\label{sec:results-where}\label{sec:results-diagnostics}

The predictor directly resolves the early-frame and spatial noise patterns from Section~\ref{sec:gaps}. On \YarisData{}, its first-frame position RMSE is \PctFirstDefVsGeoTest\% below GeoTransolver's (Appendix~\ref{app:symptoms}). In Figure~\ref{fig:components}, \DeFormer{}'s error varies smoothly over the A-pillar and hood rather than oscillating over individual cells, while on the dash panel and toe pan (the barrier between engine bay and cabin) residual error concentrates around folds and openings (deformed component views in Appendix~\ref{app:additional}, Figure~\ref{fig:case-components}).

Temporal consistency improves alongside spatial smoothness. On \YarisData{}, the predictor halves GeoTransolver's acceleration error from $\BenchYarisAccelGeoRel$ to $\BenchYarisAccelDefNC$\,g (Table~\ref{tab:diagnostics}), and the corrector lowers it further to $\BenchYarisAccelDef$\,g, whereas widening GeoTransolver has little effect. Figure~\ref{fig:motivation}d shows that \DeFormer{}'s RMS nodal acceleration magnitudes also track ground truth closely (noise-averaging analysis in Appendix~\ref{app:noise}).

\subsection{Contact correction}
\label{sec:results-contact}

The corrector's main impact is geometric rather than pooled position accuracy. The predictor already reduces spurious shell crossings relative to GeoTransolver, and the corrector cuts them sharply further (by \PctBenchYarisSpurCorVsLocal\% on \YarisData{}, to $\BenchYarisSpurDef$ per $10^5$ node-frames), showing that a small change in position RMSE can mask a large improvement in contact geometry. The wall clamp removes all remaining rigid-wall crossings (Table~\ref{tab:diagnostics}).

A matched-corrector control on \YarisData{} separates message passing from contact edges. Training correctors with and without contact edges on the same frozen predictor yields essentially identical position RMSE and acceleration error, showing that mesh message passing, rather than contact, accounts for the corrector's modest accuracy gain (Appendix~\ref{app:contact-controls}, Table~\ref{tab:contact}). Including contact edges, however, eliminates \PctCorCrossVsDefTest\% of the predictor's spurious shell crossings.

\subsection{Crash pulse and cabin intrusion}
\label{sec:vehicle}

On the instrumented \YarisData{} test cases (Table~\ref{tab:vehicle-metrics}), \DeFormer{} and its predictor cut GeoTransolver's crash-pulse peak-deceleration error by more than half (from $\PulsePeakGeoTest$ to $\PulsePeakCorTest$ and $\PulsePeakNCTest$\,g) and halve the relative $L_2$ waveform error, while GeoTransolver achieves the lowest dynamic-crush error. For cabin intrusion, \DeFormer{} reduces left A-pillar peak error fivefold (from $\IntrApLPeakGeoTest$ to $\IntrApLPeakCorTest\mm$) and lowers frame-angle error, whereas toe-pan peak errors stay within a millimeter across all three models (full metric definitions and readings in Appendix~\ref{app:vehicle-metrics}).

\subsection{Beyond GeoTransolver}
\label{sec:generality}

Because the local stages attach to any global backbone that maps node features to node features, we tested them on Transolver as well. On \YarisData{}, adding the local encoder and two-stage local decoder cuts Transolver's test position RMSE by \PctBenchYarisTransolverLocalVsAlone\%, from $\BenchYarisTransolver$ to $\BenchYarisTransolverLocal\mm$, whereas widening Transolver beyond this parameter count yields $\BenchYarisTransolverWide\mm$ (Table~\ref{tab:main}). Acceleration error and spurious crossings likewise drop, and a corrector reduces both further (Table~\ref{tab:diagnostics}; details in Appendix~\ref{app:other-backbones}).

\section{Limitations}
\label{sec:limitations}

\paragraph{Attribution.}
Our comparisons evaluate the combined predictor (local encoder, two-stage local decoder, and mesh-context FiLM adapters) against released and parameter-matched backbones. We have not isolated individual components via encoder-only, decoder-only, or adapter-only controls, nor trained a corrector directly on frozen GeoTransolver.

\begingroup
\makeatletter
\widowpenalty\@M
\makeatother
\paragraph{Contact and physical validity.}
Reducing geometric crossings does not guarantee physically accurate contact: contact edges occasionally suppress genuine subframe intrusion (Appendix~\ref{app:additional}, Figure~\ref{fig:plausibility}b), \DeFormer{} does not enforce hard non-penetration, and contact forces, energy balance, and occupant loads remain unmeasured. In addition, the corrector trains on predictor training residuals that are smaller than the test residuals it encounters at inference (Appendix~\ref{app:corrector-shift}).
\par
\endgroup

\paragraph{Rigid motion.}
Local stencils do not address bulk rigid-body motion. Between $\LateFromMsTest$ and $\LateToMsTest\ms$ on \YarisData{} test cases, whole-vehicle translation accounts for \CorLateTrShareTest\% of \DeFormer{}'s squared error (Appendix~\ref{app:error-structure}), and none of the rigid-motion heads we explored improved error beyond seed variation (Appendix~\ref{app:abl-design}). Treating this global error component will require a different mechanism.

\paragraph{Scope.}
The \YarisData{} benchmark varies shell thicknesses on a fixed mesh, leaving unseen geometries and varying component counts untested, and the dataset is not public. The pulse and intrusion comparison scores one trained model of each kind (Table~\ref{tab:vehicle-metrics}), where the accuracy tables average three seeds. We also have not benchmarked standalone MeshGraphNet, Transolver++, AB-UPT, or direct design-variable regression under this protocol.

\allowbreak
\section{Conclusion}
\label{sec:conclusion}

\DeFormer{} pairs an unchanged global neural operator with local neighborhood attention and a decoupled, contact-aware corrector for time-conditional crash simulation. On \YarisData{}, the local stages substantially improve position accuracy and temporal consistency, and transfer cleanly to Transolver, while matched controls show that the corrector's modest accuracy gain stems from mesh message passing and its contact edges primarily eliminate spurious shell crossings. These findings highlight the value of decoupling local deformation accuracy from contact geometry in crash surrogates. Code built on NVIDIA PhysicsNeMo~\citep{physicsnemo} (\url{https://github.com/NVIDIA/physicsnemo/tree/main}) is released.

\bibliographystyle{plainnat}
{\small\raggedright\setlength{\bibsep}{2pt plus 1pt}\bibliography{refs}}

@inproceedings{wu2024transolver,
  title     = {Transolver: A Fast Transformer Solver for {PDEs} on General Geometries},
  author    = {Wu, Haixu and Luo, Huakun and Wang, Haowen and Wang, Jianmin and Long, Mingsheng},
  booktitle = {International Conference on Machine Learning (ICML)},
  year      = {2024},
  note      = {arXiv:2402.02366}
}

@inproceedings{luo2025transolverpp,
  title     = {Transolver++: An Accurate Neural Solver for {PDEs} on Million-Scale Geometries},
  author    = {Luo, Huakun and Wu, Haixu and Zhou, Hang and Xing, Lanxiang and Di, Yichen and Wang, Jianmin and Long, Mingsheng},
  booktitle = {International Conference on Machine Learning (ICML)},
  series    = {Proceedings of Machine Learning Research},
  volume    = {267},
  pages     = {41432--41449},
  year      = {2025},
  note      = {arXiv:2502.02414}
}

@article{adams2026geotransolver,
  title   = {{GeoTransolver}: Learning Physics on Irregular Domains Using Multi-scale Geometry Aware Physics Attention Transformer},
  author  = {Adams, Corey and Ranade, Rishikesh and Cherukuri, Ram and Choudhry, Sanjay},
  journal = {arXiv preprint arXiv:2512.20399},
  year    = {2025}
}

@article{puri2026flare,
  title   = {{FLARE}: Fast Low-rank Attention Routing Engine},
  author  = {Puri, Vedant and Joglekar, Aditya and Bandreddi, Sri Datta Ganesh and Ferguson, Kevin and Chen, Yu-hsuan and Zhang, Yongjie Jessica and Kara, Levent Burak},
  journal = {arXiv preprint arXiv:2508.12594},
  year    = {2025}
}

@inproceedings{pfaff2021meshgraphnets,
  title     = {Learning Mesh-Based Simulation with Graph Networks},
  author    = {Pfaff, Tobias and Fortunato, Meire and Sanchez-Gonzalez, Alvaro and Battaglia, Peter W.},
  booktitle = {International Conference on Learning Representations (ICLR)},
  year      = {2021},
  note      = {arXiv:2010.03409}
}

@inproceedings{allen2023fignet,
  title     = {Learning Rigid Dynamics with Face Interaction Graph Networks},
  author    = {Allen, Kelsey R. and Rubanova, Yulia and Lopez-Guevara, Tatiana and Whitney, William and Sanchez-Gonzalez, Alvaro and Battaglia, Peter and Pfaff, Tobias},
  booktitle = {International Conference on Learning Representations (ICLR)},
  year      = {2023},
  note      = {arXiv:2212.03574}
}

@article{lam2023graphcast,
  title   = {Learning Skillful Medium-Range Global Weather Forecasting},
  author  = {Lam, Remi and Sanchez-Gonzalez, Alvaro and Willson, Matthew and Wirnsberger, Peter and Fortunato, Meire and Alet, Ferran and Ravuri, Suman and Ewalds, Timo and Eaton-Rosen, Zach and Hu, Weihua and Merose, Alexander and Hoyer, Stephan and Holland, George and Vinyals, Oriol and Stott, Jacklynn and Pritzel, Alexander and Mohamed, Shakir and Battaglia, Peter},
  journal = {Science},
  volume  = {382},
  number  = {6677},
  pages   = {1416--1421},
  year    = {2023}
}

@article{curtosi2026crash,
  title   = {Crash Assessment via Mesh-Based Graph Neural Networks and Physics-Aware Attention},
  author  = {Curtosi, Gabriel and Ruiz Ruiz, Carlos Manuel and Cavaliere, Fabiola and Larr{\'a}yoz Izcara, Xabier},
  journal = {arXiv preprint arXiv:2605.11784},
  year    = {2026}
}

@techreport{nabian2025crash,
  title       = {Automotive Crash Dynamics Modeling Accelerated with Machine Learning},
  author      = {Nabian, Mohammad Amin and Chavare, Sudeep and Akhare, Deepak and Ranade, Rishikesh and Cherukuri, Ram and Tadepalli, Srinivas},
  institution = {SAE International},
  type        = {SAE Technical Paper},
  number      = {2026-01-0568},
  year        = {2026},
  doi         = {10.4271/2026-01-0568},
  note        = {arXiv:2510.15201}
}

@article{akhare2026crash,
  title   = {High-Fidelity Industrial Crash Dynamics Prediction via Geometry-Aware Operator Learning with Memory-Efficient Low-Rank Attention},
  author  = {Akhare, Deepak and Nabian, Mohammad Amin and Adams, Corey and Chavare, Sudeep and Choudhry, Sanjay},
  journal = {arXiv preprint arXiv:2605.27758},
  year    = {2026}
}

@inproceedings{hassani2023natten,
  title     = {Neighborhood Attention Transformer},
  author    = {Hassani, Ali and Walton, Steven and Li, Jiachen and Li, Shen and Shi, Humphrey},
  booktitle = {IEEE/CVF Conference on Computer Vision and Pattern Recognition (CVPR)},
  year      = {2023},
  note      = {arXiv:2204.07143}
}

@inproceedings{zhao2021pointtransformer,
  title     = {Point Transformer},
  author    = {Zhao, Hengshuang and Jiang, Li and Jia, Jiaya and Torr, Philip H. S. and Koltun, Vladlen},
  booktitle = {IEEE/CVF International Conference on Computer Vision (ICCV)},
  year      = {2021},
  note      = {arXiv:2012.09164}
}

@inproceedings{alkin2024upt,
  title     = {Universal Physics Transformers: A Framework for Efficiently Scaling Neural Operators},
  author    = {Alkin, Benedikt and F{\"u}rst, Andreas and Schmid, Simon and Gruber, Lukas and Holzleitner, Markus and Brandstetter, Johannes},
  booktitle = {Advances in Neural Information Processing Systems (NeurIPS)},
  year      = {2024},
  note      = {arXiv:2402.12365}
}

@inproceedings{li2023gino,
  title     = {Geometry-Informed Neural Operator for Large-Scale {3D} {PDEs}},
  author    = {Li, Zongyi and Kovachki, Nikola and Choy, Chris and Li, Boyi and Kossaifi, Jean and Otta, Shourya and Nabian, Mohammad Amin and Stadler, Maximilian and Hundt, Christian and Azizzadenesheli, Kamyar and Anandkumar, Anima},
  booktitle = {Advances in Neural Information Processing Systems (NeurIPS)},
  year      = {2023},
  note      = {arXiv:2309.00583}
}

@inproceedings{zhdanov2025erwin,
  title     = {Erwin: A Tree-based Hierarchical Transformer for Large-scale Physical Systems},
  author    = {Zhdanov, Maksim and Welling, Max and van de Meent, Jan-Willem},
  booktitle = {International Conference on Machine Learning (ICML)},
  series    = {Proceedings of Machine Learning Research},
  volume    = {267},
  year      = {2025},
  note      = {arXiv:2502.17019}
}

@inproceedings{perez2018film,
  title     = {{FiLM}: Visual Reasoning with a General Conditioning Layer},
  author    = {Perez, Ethan and Strub, Florian and de Vries, Harm and Dumoulin, Vincent and Courville, Aaron},
  booktitle = {AAAI Conference on Artificial Intelligence},
  year      = {2018},
  note      = {arXiv:1709.07871}
}

@inproceedings{tancik2020fourier,
  title     = {Fourier Features Let Networks Learn High Frequency Functions in Low Dimensional Domains},
  author    = {Tancik, Matthew and Srinivasan, Pratul P. and Mildenhall, Ben and Fridovich-Keil, Sara and Raghavan, Nithin and Singhal, Utkarsh and Ramamoorthi, Ravi and Barron, Jonathan T. and Ng, Ren},
  booktitle = {Advances in Neural Information Processing Systems (NeurIPS)},
  year      = {2020},
  note      = {arXiv:2006.10739}
}

@article{chen2016checkpointing,
  title   = {Training Deep Nets with Sublinear Memory Cost},
  author  = {Chen, Tianqi and Xu, Bing and Zhang, Chiyuan and Guestrin, Carlos},
  journal = {arXiv preprint arXiv:1604.06174},
  year    = {2016}
}

@inproceedings{dao2022flashattention,
  title     = {{FlashAttention}: Fast and Memory-Efficient Exact Attention with {IO}-Awareness},
  author    = {Dao, Tri and Fu, Daniel Y. and Ermon, Stefano and Rudra, Atri and R{\'e}, Christopher},
  booktitle = {Advances in Neural Information Processing Systems (NeurIPS)},
  year      = {2022},
  note      = {arXiv:2205.14135}
}

@misc{jordan2024muon,
  title        = {Muon: An Optimizer for Hidden Layers in Neural Networks},
  author       = {Jordan, Keller and Jin, Yuchen and Boza, Vlado and You, Jiacheng and Cesista, Franz and Newhouse, Laker and Bernstein, Jeremy},
  howpublished = {\url{https://kellerjordan.github.io/posts/muon/}},
  year         = {2024}
}

@article{liu2025muonscalable,
  title   = {Muon is Scalable for {LLM} Training},
  author  = {Liu, Jingyuan and Su, Jianlin and Yao, Xingcheng and Jiang, Zhejun and Lai, Guokun and Du, Yulun and Qin, Yidao and Xu, Weixin and Lu, Enzhe and Yan, Junjie and Chen, Yanru and Zheng, Huabin and Liu, Yibo and Liu, Shaowei and Yin, Bohong and He, Weiran and Zhu, Han and Wang, Yuzhi and Wang, Jianzhou and Dong, Mengnan and Zhang, Zheng and Kang, Yongsheng and Zhang, Hao and Xu, Xinran and Zhang, Yutao and Wu, Yuxin and Zhou, Xinyu and Yang, Zhilin},
  journal = {arXiv preprint arXiv:2502.16982},
  year    = {2025}
}

@misc{radioss_type7,
  title        = {Radioss Reference Guide: {/INTER/TYPE7}},
  author       = {{Altair Engineering}},
  howpublished = {\url{https://help.altair.com/hwsolvers/rad/topics/solvers/rad/inter_type7_starter_r.htm}},
  year         = {2026},
  note         = {Accessed October 2026}
}

@misc{lsdyna_manual,
  title        = {{LS-DYNA} Keyword User's Manual},
  author       = {{Ansys / Livermore Software Technology}},
  year         = {2024}
}

@misc{physicsnemo,
  title        = {{NVIDIA PhysicsNeMo}: An Open-Source Framework for Physics-Based Deep Learning},
  author       = {{NVIDIA}},
  howpublished = {\url{https://github.com/NVIDIA/physicsnemo}},
  year         = {2026}
}

@inproceedings{hao2023gnot,
  title     = {{GNOT}: A General Neural Operator Transformer for Operator Learning},
  author    = {Hao, Zhongkai and Wang, Zhengyi and Su, Hang and Ying, Chengyang and Dong, Yinpeng and Liu, Songming and Cheng, Ze and Song, Jian and Zhu, Jun},
  booktitle = {International Conference on Machine Learning (ICML)},
  year      = {2023}
}

@article{kovachki2023neuraloperator,
  title   = {Neural Operator: Learning Maps Between Function Spaces with Applications to {PDEs}},
  author  = {Kovachki, Nikola and Li, Zongyi and Liu, Burigede and Azizzadenesheli, Kamyar and Bhattacharya, Kaushik and Stuart, Andrew and Anandkumar, Anima},
  journal = {Journal of Machine Learning Research},
  volume  = {24},
  number  = {89},
  year    = {2023}
}

@inproceedings{jaegle2021perceiver,
  title     = {Perceiver: General Perception with Iterative Attention},
  author    = {Jaegle, Andrew and Gimeno, Felix and Brock, Andrew and Zisserman, Andrew and Vinyals, Oriol and Carreira, Jo{\~a}o},
  booktitle = {International Conference on Machine Learning (ICML)},
  year      = {2021}
}

@inproceedings{rampasek2022gps,
  title     = {Recipe for a General, Powerful, Scalable Graph Transformer},
  author    = {Ramp{\'a}{\v{s}}ek, Ladislav and Galkin, Mikhail and Dwivedi, Vijay Prakash and Luu, Anh Tuan and Wolf, Guy and Beaini, Dominique},
  booktitle = {Advances in Neural Information Processing Systems (NeurIPS)},
  year      = {2022}
}

@inproceedings{liu2021swin,
  title     = {Swin Transformer: Hierarchical Vision Transformer using Shifted Windows},
  author    = {Liu, Ze and Lin, Yutong and Cao, Yue and Hu, Han and Wei, Yixuan and Zhang, Zheng and Lin, Stephen and Guo, Baining},
  booktitle = {IEEE/CVF International Conference on Computer Vision (ICCV)},
  year      = {2021}
}

@article{alkin2025abupt,
  title   = {{AB-UPT}: Scaling Neural {CFD} Surrogates for High-Fidelity Automotive Aerodynamics Simulations via Anchored-Branched Universal Physics Transformers},
  author  = {Alkin, Benedikt and Bleeker, Maurits and Kurle, Richard and Kronlachner, Tobias and Sonnleitner, Reinhard and Dorfer, Matthias and Brandstetter, Johannes},
  journal = {Transactions on Machine Learning Research},
  year    = {2025},
  note    = {arXiv:2502.09692}
}

@book{huang2002crash,
  title     = {Vehicle Crash Mechanics},
  author    = {Huang, Matthew},
  publisher = {CRC Press},
  address   = {Boca Raton, FL},
  year      = {2002},
  doi       = {10.1201/9781420041866}
}

@misc{fmvss208,
  title        = {{Federal Motor Vehicle Safety Standard No.~208: Occupant Crash Protection}, 49 {CFR} 571.208},
  author       = {{U.S. National Highway Traffic Safety Administration}},
  howpublished = {Code of Federal Regulations},
  year         = {2026},
  url          = {https://www.law.cornell.edu/cfr/text/49/571.208},
  note         = {Accessed 29 October 2026}
}

@article{vanratingen2016euroncap,
  title   = {The {European} {New} {Car} {Assessment} {Programme}: A Historical Review},
  author  = {van Ratingen, Michiel and Williams, Aled and Lie, Anders and Seeck, Andre and Castaing, Pierre and Kolke, Reinhard and Adriaenssens, Guido and Miller, Andrew},
  journal = {Chinese Journal of Traumatology},
  volume  = {19},
  number  = {2},
  pages   = {63--69},
  year    = {2016},
  doi     = {10.1016/j.cjtee.2015.11.016}
}

@article{duddeck2008multidisciplinary,
  title   = {Multidisciplinary Optimization of Car Bodies},
  author  = {Duddeck, Fabian},
  journal = {Structural and Multidisciplinary Optimization},
  volume  = {35},
  number  = {4},
  pages   = {375--389},
  year    = {2008},
  doi     = {10.1007/s00158-007-0130-6}
}

@article{fang2017crashworthiness,
  title   = {On Design Optimization for Structural Crashworthiness and Its State of the Art},
  author  = {Fang, Jianguang and Sun, Guangyong and Qiu, Na and Kim, Nam H. and Li, Qing},
  journal = {Structural and Multidisciplinary Optimization},
  volume  = {55},
  number  = {3},
  pages   = {1091--1119},
  year    = {2017},
  doi     = {10.1007/s00158-016-1579-y}
}

@book{belytschko2014nonlinear,
  title     = {Nonlinear Finite Elements for Continua and Structures},
  author    = {Belytschko, Ted and Liu, Wing Kam and Moran, Brian and Elkhodary, Khalil I.},
  edition   = {Second},
  publisher = {Wiley},
  address   = {Chichester},
  year      = {2014}
}

@article{leguennec2018crash,
  title   = {A Parametric and Non-Intrusive Reduced Order Model of Car Crash Simulation},
  author  = {Le Guennec, Y. and Brunet, J.-P. and Daim, F.-Z. and Chau, M. and Tourbier, Y.},
  journal = {Computer Methods in Applied Mechanics and Engineering},
  volume  = {338},
  pages   = {186--207},
  year    = {2018},
  doi     = {10.1016/j.cma.2018.03.005}
}

@article{kneifl2025multihierarchical,
  title   = {Multi-Hierarchical Surrogate Learning for Explicit Structural Dynamical Systems Using Graph Convolutional Neural Networks},
  author  = {Kneifl, Jonas and Fehr, J{\"o}rg and Brunton, Steven L. and Kutz, J. Nathan},
  journal = {Computational Mechanics},
  volume  = {75},
  number  = {3},
  pages   = {1115--1135},
  year    = {2025},
  doi     = {10.1007/s00466-024-02553-6}
}

@inproceedings{yu2024hcmt,
  title     = {Learning Flexible Body Collision Dynamics with Hierarchical Contact Mesh Transformer},
  author    = {Yu, Youn-Yeol and Choi, Jeongwhan and Cho, Woojin and Lee, Kookjin and Kim, Nayong and Chang, Kiseok and Woo, Chang-Seung and Kim, Ilho and Lee, Seok-Woo and Yang, Joon-Young and Yoon, Sooyoung and Park, Noseong},
  booktitle = {International Conference on Learning Representations (ICLR)},
  year      = {2024},
  note      = {arXiv:2312.12467}
}

@article{lanthaler2025nonlocality,
  title   = {Nonlocality and Nonlinearity Implies Universality in Operator Learning},
  author  = {Lanthaler, Samuel and Li, Zongyi and Stuart, Andrew M.},
  journal = {Constructive Approximation},
  volume  = {62},
  number  = {2},
  pages   = {261--303},
  year    = {2025},
  doi     = {10.1007/s00365-025-09718-3}
}

@article{nabian2024xmeshgraphnet,
  title   = {{X-MeshGraphNet}: Scalable Multi-Scale Graph Neural Networks for Physics Simulation},
  author  = {Nabian, Mohammad Amin and Liu, Chang and Ranade, Rishikesh and Choudhry, Sanjay},
  journal = {arXiv preprint arXiv:2411.17164},
  year    = {2024}
}

@misc{upscale2023cordis,
  author       = {{European Commission}},
  title        = {{UPSCALE}: Upscaling Product Development Simulation Capabilities Exploiting Artificial Intelligence for Electrified Vehicles},
  howpublished = {CORDIS project fact sheet},
  year         = {2023},
  doi          = {10.3030/824306},
  url          = {https://cordis.europa.eu/project/id/824306},
  note         = {Grant agreement 824306. Updated March 24, 2023; accessed November 17, 2026}
}

\appendix
\onecolumn
\raggedbottom
\section{Architecture details and proofs}
\label{app:arch}

\subsection{Global stage, time embedding and adapters}
\label{app:backbone}

\paragraph{Predictor inputs.}
Here MLP denotes a multilayer perceptron.
Positions and nodal features are standardized with training-set statistics and written $\tilde X$ and $\tilde\theta$. The node input is $\bm u_i=[\tilde{\pos}^0_i,\tilde\theta_i,\tcode(t)]$, with $\tcode(t)$ a learned Fourier embedding of the query time~\citep{tancik2020fourier} that the baselines receive too.

\paragraph{Time embedding.}
Future frame $n$ is labeled $\bar t_n=(n-1)/T_{\max}$, with $T_{\max}$ fixed per dataset ($T_{\max}=30$ future frames on the \YarisData{} dataset, the longest run), so that a time has the same label in every case. It is embedded as
\begin{equation}
  \tcode(\bar t)=\MLP\big([\,\bar t,\ \sin 2\pi l\bar t,\ \cos 2\pi l\bar t\,]_{l=1}^{8}\big)\in\R^{32},
  \label{eq:timecode}
\end{equation}
The MLP has a SiLU between its linear layers. The embedding is appended to every node input and supplied to the context builder as its global input. It fills the last $32$ channels of every context token. The other channels, the geometry tokens, do not depend on time.

\paragraph{Global stage.}
The node encoder is an MLP with a hidden layer of width $512$ and an output of width $256$. Let $\bm z_i$ denote its output. The context builder computes ball-query features from the standardized reference coordinates, at radii $0.05$ and $0.25$ with $8$ and $32$ neighbors ($64$ channels), so the block input $\bm\xi_i=[\bm z_i,\bm b_i]$ has width $320$. It also computes $128$ geometry tokens $G$ per head from the two scales and the reference geometry; with the time embedding appended, they form the context tokens $C$. Then follow $L=6$ pre-normalized FLARE blocks (Eq.~\eqref{eq:flare}), each with $H=8$ heads of width $d_h=40$, $M=128$ learned queries and MLPs of expansion ratio $4$. A learned sigmoid weight between self- and cross-attention starts at an equal mix, and the output head is a LayerNorm and a linear layer. GeoTransolver as released uses exactly this backbone; the parameter-matched baseline widens the node width to $\MatchedWidth$.

\paragraph{Mesh context and adapters.}
The mesh context is $\bm c_i=\LN\big(U_x(\tilde{\pos}^0_i)+U_g(\bar G)\big)\in\R^{256}$, with $\bar G$ the mean of the geometry tokens over tokens and heads and $U_x$, $U_g$ two-layer ReLU MLPs of width $256$. It does not depend on time. Each local layer is preceded by its own feature-wise affine (FiLM) adapter~\citep{perez2018film} $\mathcal{A}(\bm s,\bm c)=\bm s+\tanh(\bm\gamma)\odot\LN(\bm s)+\bm\beta$, $[\bm\gamma,\bm\beta]=W\bm c+\bm b$, with $W=0$ and $\bm b=0$ at initialization, so that it starts as the identity and its multiplicative part stays bounded.

The provisional-shape decoder $D_c$ is a LayerNorm and a linear layer. The refinement decoder $D_r$ is an MLP with two hidden layers of width $256$. The gates start at $\alpha=0$ and $\eta=1$. Both decoders end in zero-initialized linear layers.

\paragraph{Local encoder.}
We place one neighborhood-attention layer $\mathcal{L}_{\mathrm{enc}}$ before the global stage, so that the latents it routes already describe each node's neighborhood. We initialize the encoder as the identity, preserving the features passed to the global stage. Its update enters through a residual gate $\alpha$ initialized at zero:
\begin{equation}
  \bm z^{\mathrm{in}}_i=\bm z_i+\alpha\,\big(\mathcal{L}_{\mathrm{enc}}(\mathcal{A}_{\mathrm{enc}}(\bm z,\bm c))_i-\bm z_i\big).
  \label{eq:gates}
\end{equation}

\paragraph{Two-stage local decoder.}
We decode a provisional shape and then add a gated refinement. Stage A takes the global stage's output $\bm\Phi$ and predicts a provisional shape $\hat X_c$, which the loss supervises directly. Stage B refines it with a gated correction:
\begin{equation}
  \bm\Psi_A=\mathcal{L}_A\big(\mathcal{A}_A(\Pi\bm\Phi,\bm c)\big),\quad
  \hat{\tilde X}_c=\tilde X^0+D_c(\bm\Psi_A),\quad
  \bm\Psi_B=\mathcal{L}_B\big(\mathcal{A}_B(\bm\Psi_A,\bm c)\big),\quad
  \hat{\tilde X}=\hat{\tilde X}_c+\eta\,D_r(\bm\Psi_B).
  \label{eq:twostage}
\end{equation}
Each stage is one neighborhood-attention layer with its own parameters; $\Pi$ is a linear projection and $\eta$ a learned gate.

The node-wise decoders $D_c$ and $D_r$ end in zero-initialized layers, so that the predictor starts from the reference configuration. With the training cases' per-axis position mean $\bm\mu$ and standard deviation $\bm\sigma$, $\hat X=\bm\mu+\bm\sigma\odot\hat{\tilde X}$ gives the prediction in millimeters, and $\hat X_c$ likewise.

\subsection{Neighborhood attention}
\label{app:operators}

For a latent $\lat_i\in\R^{256}$, a neighborhood-attention layer computes per head
\begin{equation}
  s_{ij}=\frac{\bm q_i^\top\bm k_j}{\sqrt{d_h}}+\bm w^\top\bm e_{ij},\quad
  a_{ij}=\softmax_{j\in\Nk(i)}s_{ij},\quad
  \bm m_i=\sum_{j\in\Nk(i)}a_{ij}\,(\bm v_j-\bm v_i),\quad
  \bar{\bm e}_i=\sum_{j\in\Nk(i)}a_{ij}\,\bm e_{ij},
  \label{eq:attn}
\end{equation}
with queries and keys from $\LN(\lat)$, values from the raw residual stream, and $\bm e_{ij}$ a learned encoding of the standardized reference offset and its length. The update concatenates before its nonlinearity, as a MeshGraphNet node update does,
\begin{equation}
  \lat_i\leftarrow\lat_i+\LN\Big(\MLP\big([\LN(\lat_i),\bm m_i,\bar{\bm e}_i,\lse_i]\big)\Big),
  \label{eq:attn-update}
\end{equation}
where $\lse_i=\log\sum_j e^{s_{ij}}$ per head carries the attention mass that the softmax normalizes away. We use $k=32$, $H=8$ and $d_h=32$; logits, bias, softmax and log-sum-exp are computed in float32.

\begin{remark}
With difference values, $\bm m=-(I-A)V$ per head, where $A$ is the row-stochastic attention matrix supported on the stencil: the message is minus the random-walk Laplacian $I-A$ of a learned, input-dependent, anisotropic graph, applied to the values. It depends on node $i$'s neighbors' values relative to its own, which is the kind of interaction that Proposition~\ref{prop:rank} shows the global stage does not have.
\end{remark}

\paragraph{Stencils.}
We compare each node with a fixed set of neighbors, chosen once in the reference configuration: its stencil $\Nk(i)$, the node and its $k=32$ nearest neighbors. Because the stencil is fixed in the material, two nodes that start as neighbors stay neighbors however the shell folds. We find neighbors by Euclidean distance, so that the predictor needs node positions only and no mesh connectivity. Geodesic distance along the mesh edges is an option; Appendix~\ref{app:abl-design} compares the two stencils.

Geodesic stencils run a bounded Dijkstra search per node along the structural edges weighted by reference lengths; Euclidean stencils use a KD-tree on the reference positions of the kept nodes. Stencils are computed once per reference mesh, cached by a content hash, and padded by repeating a valid index with a false mask.

\subsection{Corrector}
\label{app:corrector-arch}

The corrector is a MeshGraphNet processor with \CorLayers{} layers of width \CorWidth{} and sum aggregation. Its processor MLPs have two hidden layers with ReLU and an output LayerNorm, and its node, mesh-edge and contact-edge encoders have one hidden layer. Its decoder is a LayerNorm and a zero-initialized linear layer, so that it returns the frozen predictor's prediction at initialization. Node inputs are the standardized reference coordinates, nodal features, time embedding and the frozen predictor's standardized displacement ($39$ channels when thickness is the only nodal feature). Each shell edge carries $[\bm g^0_{ij},\hat{\bm g}_{ij},\hat{\bm g}_{ij}-\bm g^0_{ij}]$ with $\bm g=[\Delta\pos,\|\Delta\pos\|]$ in the standardized reference and predicted configurations, standardized again over the mesh's edges ($12$ channels). Each contact pair becomes directed edges between the node and each facet vertex, carrying the pair's eight geometric features of Appendix~\ref{app:contact-search}, the vertex's barycentric weight and the edge's direction ($10$ channels). The frozen predictor runs in the same forward pass and receives no gradient.

\paragraph{Corrector update and training.}
We train the correction separately on the predictor's frozen output, leaving the predictor unchanged. This permits evaluation with and without correction on the same prediction. The update is
\begin{equation}
  \hat{\tilde X}^{\mathrm{cor}}=\hat{\tilde X}+\mathcal{G}\Big(\big[\tilde{\pos}^0_i,\tilde\theta_i,\tcode(t),\hat{\tilde\pos}_i-\tilde\pos^0_i\big]_i;\ E_{\mathrm{mesh}}(\hat{\tilde X}),\ E_{\mathrm{contact}}(\hat X)\Big).
  \label{eq:corrector}
\end{equation}
The corrector uses the first term of Eq.~\eqref{eq:loss}; the predictor is recomputed on the fly and receives no gradient. Its contact edges take the role of MeshGraphNet's world edges~\citep{pfaff2021meshgraphnets}, found on a predicted state rather than an observed one. The difference between reference and predicted mesh-edge geometry describes stretching and folding. With a receptive field of \CorLayers{} mesh hops, the corrector addresses local residuals rather than whole-vehicle motion. Table~\ref{tab:hparams} gives its training epochs.

\paragraph{Nodes without mesh edges.}
On \YarisData{}, about \YarisNoMeshEdgeShare\% of kept nodes belong to no shell element, mostly in the seats' solid foam. They reach the corrector only through contact edges and its node-wise update.

\paragraph{Residual shift.}
\label{app:corrector-shift}
The corrector learns from the frozen predictor's training residuals, which are smaller than its test residuals. The predictor's final training position RMSE is at most $\YarisTrainRMSEBound\mm$, against $\DefFortyTwoTest\mm$ on the test cases. Training the predictor on folds of the training set and the corrector on its held-out predictions would remove this shift; we have not done so.

\subsection{Attaching the local stages to Transolver}
\label{app:other-backbones}

Transolver~\citep{wu2024transolver} has six blocks of width $256$ with $128$ slices and receives the shared Fourier time embedding in its node inputs. On it, the local encoder takes the latent of Transolver's preprocessing layer and adds its gated residual before the first block, with the gate at zero at initialization. We replace the last block's output head to return the full-width latent. Stage A of the local decoder predicts the provisional shape. Stage B, an independent copy, adds a zero-initialized gated correction. Transolver has no geometry context from which to build a mesh context, so its local stages have no FiLM adapters.

\paragraph{Transfer test results.}
The local encoder and two-stage local decoder attach to any global stage that maps node features to node features. We attached them to Transolver (Section~\ref{sec:experiments}), whose slice attention has the structure of Proposition~\ref{prop:rank}. On the \YarisData{} dataset, these additions lower its test position RMSE from $\BenchYarisTransolver$ to $\BenchYarisTransolverLocal\mm$, \PctBenchYarisTransolverLocalVsAlone\% lower, while a Transolver widened to more parameters than the combined model stays at $\BenchYarisTransolverWide\mm$ (Table~\ref{tab:main}). The diagnostics move in the same direction: the acceleration error falls by \PctBenchYarisAccelTransolverLocal\% and spurious shell crossings by \PctBenchYarisSpurTransolverLocal\% (Table~\ref{tab:diagnostics}). With a corrector on this predictor as well, the error falls to $\BenchYarisTransolverDefCor\mm$, \PctBenchYarisTransolverDefCorVsAlone\% below Transolver's, and the spurious shell crossings fall by a further \PctBenchYarisSpurTransolverDefCorVsLocal\%.

\subsection{Latent routing: formal statement and proof}
\label{app:proofs}

Consider a GeoTransolver FLARE head with $M$ learned queries $\bm\omega_m$. Keys $\bm k_i$, values $\bm v_i$ and queries $\bm q_i$ are projected from normalized node latent $\bm\nu_i$. The head computes
\begin{equation}
  \bm\zeta_m=\sum_{j=1}^{N}\softmax_j\big(\bm\omega_m^\top\bm k_j\big)\,\bm v_j,\qquad
  \bm y_i=\sigma(w)\sum_{m=1}^{M}\underbrace{\softmax_m\big(\bm k_i^\top\bm\omega_m\big)}_{\pi_m(\bm\nu_i)}\bm\zeta_m+\big(1-\sigma(w)\big)\,\mathrm{Attn}\big(\bm q_i,C\big),
  \label{eq:flare}
\end{equation}
where $C$ are the context tokens, built from the reference mesh and the time embedding and shared by all nodes; an output projection and an MLP with residual connections follow. The cost is $\mathcal{O}(NM)$ per block.

\paragraph{Formal statement of Proposition~\ref{prop:rank}.}
Fix the input of a FLARE head. Its output has the form $\bm y_i=\varphi(\bm\nu_i)+\sum_{m=1}^{M}\pi_m(\bm\nu_i)\,\bm\zeta_m$, where $\pi_m\ge0$, $\sum_m\pi_m=1$, and $\varphi$, $\pi_m$ and the vectors $\bm\zeta_m$ (which absorb $\sigma(w)$) are the same for every node. Hence (i) with attention weights held fixed, self-attention outputs are $PV$, where $V\in\R^{N\times d_h}$ stacks the values. The node-mixing matrix $P\in\R^{N\times N}$ has rank at most $M$. A block with $H$ heads therefore mixes nodes with spatial rank at most $HM$. (ii) By induction over $L$ blocks, the stage's output at node $i$ is a function of node $i$'s own input $\bm u_i$ and of a shared state. This shared state has dimension at most $LHMd_h+\dim C$, which does not grow with $N$. Part (i) is the low-rank property behind FLARE's name~\citep{puri2026flare}; Proposition~\ref{prop:rank} in the main text is part (ii). In our configuration, the part of the shared state that depends on the node latents has $LHMd_h=\RoutingStateLatent$ entries; the context tokens $C$ depend on the reference mesh and the time embedding alone.

\begin{proof}[Proof of Proposition~\ref{prop:rank}]
In Eq.~\eqref{eq:flare}, the weights $\softmax_j(\bm\omega_m^\top\bm k_j)$ depend on all nodes, but once they are fixed the summaries $\bm\zeta_m$ are linear in the values, $Z=A_{\mathrm{enc}}V$ with $A_{\mathrm{enc}}\in\R^{M\times N}$. The decoding weights $\pi_m(\bm\nu_i)=\softmax_m(\bm k_i^\top\bm\omega_m)$ depend on node $i$ only through $\bm k_i$, a linear function of $\bm\nu_i$, so the self-attention output is $PV$ with $P=A_{\mathrm{dec}}A_{\mathrm{enc}}$ and $A_{\mathrm{dec}}\in\R^{N\times M}$. The node-mixing matrix $P$ therefore has rank at most $M$, and as a linear map on the stacked values, $V\mapsto PV$ has rank at most $Md_h$. With $H$ heads concatenated and projected, every output channel of the self-attention lies in the sum of the $H$ column spaces of the $P_h$, of dimension at most $HM$, which proves (i). The cross-attention term depends on node $i$ through $\bm q_i$ and on the shared tokens $C$, so it is a function $\varphi(\bm\nu_i)$. The output projection, residual connections, LayerNorms and MLP act node-wise, so block $\ell$ maps $\bm\xi^{\ell}_i$ to $f_\ell(\bm\xi^{\ell}_i;S_\ell,C)$, with $S_\ell=(\bm\zeta^{h}_m)_{h,m}$ of dimension $HMd_h$, the same for all nodes. By induction, $\bm\xi^{L}_i=g(\bm u_i,\bm b_i;S_1,\dots,S_L,C)$, a function of node $i$'s input and of a shared state of dimension at most $LHMd_h+\dim C$, which proves (ii). The ball-query features $\bm b_i$ are themselves a function of the reference coordinates near node $i$, not of other nodes' latents.
\end{proof}

\paragraph{Transolver.}
Transolver's slice attention~\citep{wu2024transolver} computes, per head, slice weights $w_{im}=\softmax_m\big(W\bm x_i/\tau\big)$ from node $i$'s latent alone, and slice tokens $\bm s_m=\sum_iw_{im}\bm v_i/\sum_iw_{im}$ from linear projections $\bm v_i$ of the latents. Self-attention among the $M$ slice tokens follows, and the output $\bm y_i=\sum_mw_{im}\bm s'_m$ has the form of Proposition~\ref{prop:rank} with $\varphi=0$ (we checked this against the implementation used here). Parts (i) and (ii) therefore hold for it with the slices in place of the learned queries.

\paragraph{GeoTransolver with slice attention.}
GeoTransolver's slice-attention backbone uses the same node-wise slice weights~\citep{adams2026geotransolver}. Its global blocks apply self-attention and geometry-context cross-attention to shared slice tokens before decoding node features. These operations update the shared tokens; each node still reads them through its own slice weights. The same blockwise induction therefore gives the shared-state representation. In our time-conditional setting, reference-geometry features belong to the augmented node inputs and shared context, as above.

\paragraph{Interpretation of Proposition~\ref{prop:rank}.}
The formal result concerns interaction structure, not capacity. Pointwise maps with a single spatial average already approximate operators universally~\citep{lanthaler2025nonlocality}, so the proposition neither limits what the stage can express nor shows that routing causes any particular error. It constrains how the stage represents a fold, a strain or a clearance, each a difference between neighboring nodes, since no node's latent is compared directly with its neighbors'.

\subsection{Node-level noise under latent routing and under neighborhood attention}
\label{app:noise}

Section~\ref{sec:gaps} reports three patterns in GeoTransolver's error: a position RMSE that is already large at the first frame, an error that changes on the scale of a few mesh cells, and accelerations that are too large. Proposition~\ref{prop:rank} concerns structure and does not explain their cause. Here we compare how latent routing and neighborhood attention treat error independent between nodes, and bound the size of that component in the test measurements.

Consider \emph{node-level noise}: a zero-mean perturbation that is independent across nodes. By Proposition~\ref{prop:rank}, a latent-routing stage has the form $\bm y_i=g(\bm u_i,S)$ with a shared state $S$ of fixed dimension $n_S$. To first order, a node-level perturbation $\bm r$ therefore maps to $\delta\bm y_i=J_i\bm r_i+F_i\,\delta S$, with $J_i=\partial_{\bm u}g(\bm u_i,S)$ and $F_i=\partial_Sg(\bm u_i,S)$: the node-wise term stays uncorrelated across neighbors, and routing can couple nodes only through at most $n_S$ global modes rather than by local averaging. By contrast, a neighborhood layer mixes each node directly with its stencil $\Nk(i)$: an equal-weight average over a stencil of $k+1=33$ nodes divides the amplitude of independent node-level noise by $\sqrt{33}$ and introduces positive correlation across overlapping stencils. Under squared position loss, local smoothing attenuates high-frequency node-level error where signal energy is small while leaving large-scale motion largely unchanged, consistent with the smoother error maps and unchanged whole-vehicle translation error observed in Section~\ref{sec:limitations} and Appendix~\ref{app:error-structure}.

\paragraph{The size of the noise.}
If the error contains a component $\bm w$ that is independent between nodes and between frames, with zero mean and $\mathbb{E}\|\bm w\|^2=\sigma^2$ at every node and frame, then $\mathbb{E}\|\bm w_i-\bm w_j\|^2=2\sigma^2$ and $\mathbb{E}\|(\bm w^{n+1}-2\bm w^n+\bm w^{n-1})/\dt^2\|^2=6\sigma^2/\dt^4$. Such a component adds $\sqrt2\,\sigma$ to the edge difference and $\sqrt6\,\sigma/\dt^2$ to the acceleration error, in quadrature with the rest of the error. An error that is smooth on the mesh and in time adds little to either. Each of the three measurements of Section~\ref{sec:gaps} is therefore an upper bound on $\sigma$, close to it where that component dominates (Table~\ref{tab:noise}).

\begin{table}[htb]
  \centering\small
  \caption{Measurements bound the size $\sigma$ of error independent between nodes and frames; each estimate is an upper bound. \YarisData{} test cases, GeoTransolver and \DeFormer{} with its corrector. $\dt=\FrameSpacingTest\ms$; acceleration error is converted using $9806.65\mm\,\mathrm{s}^{-2}$. Edge differences average frames of test case~\CaseIDTest{} for the models of Figure~\ref{fig:overview}. Other rows average all test cases and the training seeds of Table~\ref{tab:main}.}
  \label{tab:noise}
  \begin{tabular}{@{}lcc@{}}
    \toprule
    $\sigma$ implied by & GeoTransolver & \DeFormer{} \\
    \midrule
    Position RMSE at the first frame & \GeoFirstTest\,mm & \CorFirstTest\,mm \\
    Edge difference of the error, divided by $\sqrt2$ & \NoiseEdgeGeoTest\,mm & \NoiseEdgeCorTest\,mm \\
    Acceleration error, times $\dt^2/\sqrt6$ & \NoiseAccelGeoTest\,mm & \NoiseAccelCorTest\,mm \\
    \bottomrule
  \end{tabular}
\end{table}

For GeoTransolver, measurements in space, time and a nearly undeformed frame imply \NoiseGeoMinTest{} to \NoiseGeoMaxTest\,mm. A single node-level component of that size would produce this agreement. For \DeFormer{}, the first two rows agree and the acceleration error implies more, so what remains of its acceleration error is not only noise in the positions. The first two rows imply a component \NoiseRatioMinTest{} to \NoiseRatioMaxTest{} times smaller in \DeFormer{}. This is comparable to the $\sqrt{33}$ factor from an equal-weight stencil average. The decoder is not a plain average, so the comparison is suggestive. The diagnostics are consistent with reduced node- and frame-independent noise. Its contribution to the total MSE reduction remains undetermined. It explains why the error is smoother; most of the gain in accuracy lies at scales larger than individual mesh cells, which these estimates do not see. The rows differ in scope, so these comparisons are rough.

\paragraph{Limits of the analysis.}
The analysis does not identify the noise source or require a trained GeoTransolver to produce noise, since a node-wise function of smooth inputs can be smooth. The first-order routing argument is local, and the trained neighborhood layers of Eq.~\eqref{eq:attn-update} are nonlinear maps on latents that can sharpen differences between neighbors as well as smooth them. A smoother error also need not be more faithful where true fine-scale deformation is suppressed, and, as in Section~\ref{sec:limitations}, which part of \DeFormer{} removes the noise remains open.

\FloatBarrier

\section{Data, metrics and training}
\label{app:data}

\paragraph{Task notation.}
The dataset consists of \emph{cases}, each an FE crash simulation of one design variant. A case's mesh $\mathcal{M}=(V,E,F)$, mostly of shell elements, has $N=|V|$ nodes, structural edges $E$ and faces $F$. The case provides nodal features $\theta\in\R^{N\times d_\theta}$, such as the shell thickness, and nodal positions $X^n\in\R^{N\times3}$, with rows $\pos^n_i$, at frames $n=0,\dots,T$ and times $t_n=n\dt$. The reference configuration is $X^0$, and $T$ can differ between cases. The design enters only through $X^0$ and $\theta$; a parameter without a nodal footprint, such as a material property, would enter as a per-case scalar broadcast to every node.

\subsection{Dataset}

\begin{table}[htb]
  \centering\small
  \caption{The dataset varies shell thicknesses on a fixed mesh. Node counts exclude masked outlier nodes.}
  \label{tab:datasets}
  \fitwidth{

\begin{tabular}{@{}lc@{}}
\toprule
 & \YarisData{} \\
\midrule
Cases & \YarisSims \\
Split (train/val./test) & \YarisTrainCases/\YarisCases/\YarisTestCases \\
Frames per case & \YarisFramesMin--\YarisFramesMax \\
Frame step (ms) & 1 (stride 5) \\
Nodes & \YarisKeptNodes \\
What varies & eight shell thicknesses \\
\bottomrule
\end{tabular}
}
\end{table}

\paragraph{\YarisData{}.}
The \YarisData{} dataset was produced by PhysicsX. Its \YarisSims{} cases simulate a frontal rigid-wall impact at $13.4\,\mathrm{m\,s^{-1}}$ of the public Toyota Yaris model and differ in eight shell-thickness design variables. The mesh has \YarisTotalNodes{} nodes in \YarisParts{} parts; runs have \YarisFramesMin--\YarisFramesMax{} frames at $1\ms$, and the dataset creator's split is \YarisTrainCases/\YarisCases/\YarisTestCases{} for training, validation and test. We train at stride $5$ ($\dt=5\ms$) on the full mesh. An outlier mask excludes \YarisExcluded{} nodes from inputs, targets and neighborhoods. These comprise \YarisFlyAway{} nodes moving more than $2$\,m from their start in any run and \YarisWall{} rigid-wall nodes. We compute per-axis position statistics with equal case weights, and thickness standardization, on kept training nodes. We freeze these with the split, mask, node count, stride and $\dt$ identifiers.

\paragraph{Time labels.}
Time-conditional models observe the reference frame only and are scored from the first future frame, $t_1=\dt$.

\subsection{Definitions}
\label{app:definitions}

For case $c$ with future frames $n=1,\dots,T_c$, kept nodes $i\in\mathcal{K}$ and position error $\bm\epsilon^n_{c,i}=\hat\pos^n_{c,i}-\pos^n_{c,i}$, the pooled position RMSE is
\begin{equation}
  \mathrm{RMSE}=\Big(\sum_c\sum_{n=1}^{T_c}\sum_{i\in\mathcal{K}}\|\bm\epsilon^n_{c,i}\|^2\Big/\sum_c T_c\,|\mathcal{K}|\Big)^{1/2},
  \label{eq:rmse}
\end{equation}
so cases with more frames weigh more. Nodal accelerations are second differences, $\acc^n_i=(\pos^{n+1}_i-2\pos^n_i+\pos^{n-1}_i)/\dt^2$, with the reference frame before the first future frame; the acceleration error is the root mean square of $\|\hat\acc^n_i-\acc^n_i\|$, pooled in the same way, in units of $g=9806.65\,\mathrm{mm\,s^{-2}}$. The \emph{edge difference} of an error field is the RMS of $\|\bm\epsilon_i-\bm\epsilon_j\|$ over shell edges $(i,j)$, computed per frame and averaged over frames. A separate statistic takes differences of the per-node RMSE map pooled over cases and frames. On \YarisData{}, training-set position standard deviations are $(\PosStdX,\PosStdY,\PosStdZ)\mm$ per axis. Thus, ball-query radii $0.05$ and $0.25$ describe ellipsoids of about $\BallSmall$ and $\BallLarge\mm$. The \emph{crush zone} is the front meter without wheels (\YarisCrushNodes{} nodes). The crossing metrics are defined in Appendix~\ref{app:penetration}.

\subsection{Crash pulse and cabin intrusion}
\label{app:vehicle-metrics}

These two families read the instrumentation of the public Toyota Yaris model, its accelerometers and intrusion points. Prediction and ground truth go through the same computation with the same settings. Section~\ref{sec:vehicle} reports the results.

\paragraph{Reading the engineering results.}
Table~\ref{tab:vehicle-metrics} scores one trained model of each kind on the \YarisData{} test cases. GeoTransolver's peak-deceleration and waveform errors are more than twice \DeFormer{}'s, while its dynamic-crush error is the lowest of the three. At the left A-pillar, \DeFormer{}'s peak-intrusion error is a fifth of GeoTransolver's and less than half the predictor's. At the toe pans, the three models' peak-intrusion errors lie within a millimeter of one another.

\paragraph{Crash pulse.}
The pulse is the deceleration of the vehicle body at the left rear-seat crossmember, where the model carries an accelerometer and where NCAP tests record the vehicle pulse. Let $x(t)$ be the position of that node along the direction of travel. Finite differences on a $1\ms$ grid give velocity $v(t)$ and deceleration $-\ddot x(t)$. Deceleration is positive in units of $g$. We apply SAE J211 CFC60, a two-pole Butterworth low-pass filter run forward and backward for zero phase. The models predict at $\dt=5\ms$ intervals. CFC60 is undefined at this spacing because its design frequency exceeds the Nyquist frequency. We therefore interpolate both trajectories to $1\ms$ before differencing, using a cubic spline through reference and future frames.

Before interpolation, we filter both $5\ms$ position trajectories identically with a second-order Butterworth low-pass at $30\,\mathrm{Hz}$, run forward and backward. Every quantity below uses these filtered trajectories. We add this step because a $5\ms$ trajectory carries no CFC60 pulse of its own. The spline fills the gaps. A predicted position error that changes from frame to frame (Section~\ref{sec:gaps}) differentiates into spurious peaks. Without the pre-filter, the peak-deceleration error on the test cases is $\PulseRawPeakCorTest$\,g for \DeFormer{} and $\PulseRawPeakGeoTest$\,g for GeoTransolver.

The pre-filter also smooths the true pulse. On ground truth alone, mean test-case peak deceleration falls from $\PulseTruePeakRawTest$ to $\PulseTruePeakTest$\,g. Peak time shifts by $\PulseBiasTimeTest\ms$ on average. The reported pulse is therefore a smoothed pulse, processed identically for prediction and ground truth, not the solver's CFC60 pulse.

From the pulse we read the peak deceleration and its time, and the velocity change $\Delta v=v_0-\min_t v(t)$, with $v_0$ the impact speed, so that rebound counts. We also read the time to zero velocity, which ends the forward motion and marks maximum crush, and the dynamic crush, the largest forward travel after the first contact with the wall at $4.6\ms$.

Euro NCAP's occupant load criterion (OLC) is a virtual occupant's constant deceleration after initial free motion. The occupant moves freely at $v_0$ for $65\mm$ relative to the vehicle, then reaches vehicle velocity within a further $235\mm$. The waveform error is the relative $L_2$ distance between the predicted and ground-truth pulses.

\paragraph{Cabin intrusion.}
Intrusion is the motion of points of the occupant compartment relative to the vehicle body. A moving frame removes the body's motion: the rigid (Kabsch) fit of a set of frame nodes from the reference configuration to each frame, $\pos_j(t)\approx R(t)\,\pos^0_j+\bm{o}(t)$. Intrusion is displacement in that frame, $\bm{u}(t)=R(t)^\top(\pos(t)-\bm{o}(t))-\pos^0$, expressed in the initial axes. From the occupant's perspective, rearward is against travel into the cabin, upward is vertical, and lateral points toward the vehicle's left. The resultant is $\|\bm{u}\|$.

We fit the frame to the kept nodes within $150\mm$ of the left rear-seat accelerometer on the part that holds most of them, a region of the rear floor (the \emph{wide frame}). The solver writes its intrusion in a frame fitted to the three nodes of the driver-seat accelerometer, a rigid triangle a few centimeters across. We do not use that frame because it turns a small error in the three predicted positions into a rotation. A meter away at the toe pan, this rotation reads as intrusion. A fit over many nodes averages such errors out. For \DeFormer{} on test cases, the mean maximum frame-angle error is $\IntrSolverAngleCorTest^\circ$ for the three-node fit and $\IntrAngleCorTest^\circ$ for the wide fit. Driver toe-pan peak-intrusion errors are $\IntrSolverTpDPeakCorTest$ and $\IntrTpDPeakCorTest\mm$, respectively.

The intrusion points are the solver's: a toe-pan and firewall grid of twelve points on the driver's side and twelve on the passenger's side, and an upper A-pillar point on each side. A region's intrusion at each time is the maximum over its points. Per region, for the rearward, upward and resultant components, we compare the peak intrusion and its time, each trajectory in its own frame.

We compare trajectory error by its RMS and maximum over time under separate frame choices. A prediction in its own frame gives the user's result. Using the ground truth's frame isolates deformation error. The frame error is reported separately: the rotation angle between the predicted and ground-truth frames, and the distance between where they place the frame nodes' initial center. Intrusion is evaluated on the predicted frames, without interpolation. It differs from the intrusion analysis of Appendix~\ref{app:additional} (Figure~\ref{fig:plausibility}c), whose frame is fitted to the rockers and B-pillars and which scores the whole dash panel.

\subsection{Training}
\label{app:training}

\paragraph{Comparison configurations.}
The baseline is GeoTransolver (FLARE variant)~\citep{adams2026geotransolver,akhare2026crash}: \DeFormer{}'s global stage on its own, with the same time embedding and a head that predicts displacements from $X^0$. We train it as released and with its node width widened from $256$ to $\MatchedWidth$ (block width $384$) at the same depth, which matches the \DeFormerNC{}'s parameter count. For the transfer study on the \YarisData{} dataset, we train Transolver~\citep{wu2024transolver} as released, widened to $\MatchedWidth$, and with \DeFormer{}'s local encoder and two-stage local decoder. The combined model has no FiLM adapters, since Transolver has no geometry context to drive them (Appendix~\ref{app:other-backbones}).

\paragraph{Physical-space loss.}
We train on the squared position error in one physical length scale, rather than per standardized axis, so that the three axes weigh equally (Appendix~\ref{app:abl-design}):
\begin{equation}
  \mathcal{L}=\frac{1}{3N}\sum_i\frac{\|\hat{\pos}_i-\pos_i\|^2}{\ell_0^2}+\lambda\,\frac{1}{3N}\sum_i\frac{\|\hat{\pos}_{c,i}-\pos_i\|^2}{\ell_0^2},\qquad \ell_0=10\mm,\ \lambda=0.1.
  \label{eq:loss}
\end{equation}

We train GeoTransolver and Transolver with the physical-space loss of Eq.~\eqref{eq:loss} too, not with the per-axis standardized loss of the released crash recipes. On the \YarisData{} dataset, the per-axis loss underweights errors along the impact direction (Appendix~\ref{app:abl-design}).

\paragraph{Shared procedure.}
Predictors and baselines share the data pipeline, the position loss of Eq.~\eqref{eq:loss}, the optimizer (Muon~\citep{jordan2024muon,liu2025muonscalable} with AdamW), schedule, precision, batch and number of epochs. One evaluator scores each model's final-epoch checkpoint on every held-out case, future frame and kept node, without early stopping or selection. The protocol predictors and baselines use three training seeds. Tables give the mean and standard deviation over seeds unless a diagnostic names a different scope.

\paragraph{Optimization.}
Muon~\citep{jordan2024muon,liu2025muonscalable} optimizes weight matrices unless their smaller dimension is below nine. The exceptions are per-head bias projections and three-channel output heads; these and all remaining parameters use AdamW. Both optimizers apply weight decay $10^{-4}$. The learning rate follows a cosine schedule, stepped per epoch, from $\LRPeakMant\times10^{-4}$ to $10^{-6}$; predictors and baselines start without warm-up, and correctors with a one-epoch linear warm-up. Training runs under bfloat16 autocast with the neighborhood-attention logits and bias, the contact geometry and the losses in float32. Each epoch visits every (case, frame) pair once in random order, one pair per GPU and optimizer step. Runs are not bitwise deterministic, because the fused kernel accumulates gradients with float32 atomics. Table~\ref{tab:hparams} lists the shared settings.

\begin{table}[tb]
  \centering\small
  \caption{Shared settings of the time-conditional recipes; settings not listed are the recipe defaults of the released code.}
  \label{tab:hparams}
  \footnotesize\setlength{\tabcolsep}{4pt}

\begin{tabular}{@{}P{0.28\linewidth}P{0.17\linewidth}|P{0.28\linewidth}P{0.20\linewidth}@{}}
\toprule
Setting & Value & Setting & Value \\
\midrule
FLARE blocks / heads / queries $M$ & 6 / 8 / 128 & Node width / block width & 256 / 320 \\
Ball-query radii (standardized) / neighbors & 0.05, 0.25 / 8, 32 & Time embedding: harmonics / width & 8 / 32 \\
Neighborhood attention: $k$ / heads / head width & 32 / 8 / 32 & Local layers: encoder / stage A / stage B & 1 / 1 / 1 \\
Gates $\alpha$, $\eta$ at initialization & 0, 1 & Loss: auxiliary weight $\lambda$ / scale $\ell_0$ & 0.1 / 10\,mm \\
Corrector: layers / width & 8 / 128 & Contact band / reference clearance & 5\,mm / 10\,mm \\
Optimizer & Muon + AdamW & Weight decay & $10^{-4}$ \\
Learning rate (cosine) & $\LRPeakMant\times10^{-4}\to10^{-6}$ & Precision & bf16; fp32 attention logits and bias, contact, loss \\
Warm-up (predictor / corrector) & none / 1 epoch & Batch & one (case, frame) per GPU, 16 GPUs \\
Predictor epochs & 60 & Corrector epochs & 30 \\
\YarisData{} stride / $\Delta t$ & 5 / 5\,ms & Scored checkpoint & final epoch \\
\bottomrule
\end{tabular}

\end{table}

\FloatBarrier

\section{Contact search, crossing metric and contact results}
\label{app:contact}

\subsection{Crossing-aware node--facet search}
\label{app:contact-search}

\paragraph{Solver inspiration.}
Explicit crash solvers resolve contact between shells with node-to-surface interfaces. In Radioss's general-purpose TYPE7 interface~\citep{radioss_type7}, every node is tested against the shell facets near it, and its gap is the distance from the facet's mid-surface minus the half-thicknesses of the two shells. A penalty force acts once that gap closes~\citep{belytschko2014nonlinear}. At inference, a time-conditional predictor has no deformed state before prediction on which to run the search. We therefore run a search inspired by TYPE7 on the predictor's own prediction $\hat X$ (Figure~\ref{fig:contact}) and pass the pairs it finds to a corrector, which learns a correction instead of computing forces (Section~\ref{sec:corrector}).

\paragraph{Pair geometry.}
Quadrilaterals are split into four triangles around their center, giving planar triangles and well-defined closest points even for warped facets. For a node $i$ and a facet $f$ with closest point $\bm p_{if}$, the distance is $\delta_{if}=\|\bm p_{if}-\pos_i\|$. As in TYPE7, the shell clearance $\delta_{if}-\tfrac12(h_i+h_f)$ subtracts the two half-thicknesses, with $h$ the shell thickness interpolated barycentrically on the facet. A pair is active while its clearance is below a band $b=5\mm$ (Figure~\ref{fig:contact}a), so the corrector also sees shells that are close but have not yet met. A node is never paired with its own facets, nor with facets closer than $10\mm$ in the reference configuration, which are structure rather than contact (panel b).

A clearance alone cannot tell a node that has passed through a shell from one approaching its far side. A side test therefore sets $o_{if}=-1$ if the node lies on the other side of the facet's mid-surface than in the reference configuration, and $o_{if}=+1$ otherwise (panel c). The signed gap
\begin{equation}
  g_{if}=o_{if}\,\delta_{if}-\tfrac12\big(h_i+h_f\big)
  \label{eq:gap}
\end{equation}
is then negative for a node that has passed through a shell.

\paragraph{Search and edge construction.}

The corrector and the crossing metric share the search of Section~\ref{sec:contact} on a deformed configuration $X$ in millimeters, though not all of its settings. The pairs excluded as structure, with clearance below $10\mm$ in the reference configuration, are mostly flanges, bends and assembled panels. A GPU bounding-volume hierarchy over thickness-padded facets proposes the candidate pairs and a fused kernel evaluates them; a pair is a candidate when its clearance, which ignores the side, is below the band.

The corrector's side test requires a current projection inside the facet and a position on the opposite side from the reference configuration. The metric's symmetric test also requires an interior reference projection. On prediction $\hat X$, candidate pairs become directed edges between nodes and facet vertices. Each carries eight geometric features (offset, distance, clearance and direction, scaled by $10\mm$), the vertex's barycentric weight, and the edge direction. Which side of the facet the node is on enters only through these features.

\subsection{Crossing metric}
\label{app:penetration}

The ground truth is not penetration-free under a geometric test: LS-DYNA's penalty contact tolerates small overlaps, and crushed folds pack shells closer than their nominal thickness. We compare prediction and ground truth at the same frame using the same search. A \emph{spurious} crossing occurs only in the prediction; a \emph{missed} crossing occurs only in the ground truth. A node's crossing depth is $\max\,\mathrm{relu}(-o_{if}\delta_{if})$ over its pairs under the symmetric side test. The node is crossed when depth exceeds $0.5\mm$. Its \emph{envelope violation}, $\max\,\mathrm{relu}(-g_{if})>0$, places it inside another shell's thickness envelope. Wall crossings count nodes more than $0.5\mm$ beyond the rigid-wall plane.

The test compares the evaluated frame with the reference configuration and does not reconstruct the path between them. An earlier version of the metric decided the side from the current configuration alone and counted nodes that had slid beside a facet's edge as crossed. Re-testing showed that only \SideOverFacet\% of the ground truth's crossed pairs had the node over the facet in the reference configuration. Every crossing count in this paper uses the corrected version, which the released evaluator computes; the earlier counts are kept with the records.

\subsection{Contact discovery on a prediction}
\label{app:contact-discovery}

On the \YarisData{} test cases, we audit the corrector's search on the development predictor's output against the same search on ground truth. Prediction-based search recovers \AuditTestRecall\% of ground-truth pairs at \AuditTestPrecision\% precision. Recall falls from \AuditTestRecallFirst\% at the first frame to \AuditTestRecallLast\% at each case's last frame. Provisional shapes inside the predictor give \AuditTestProvRecall\% recall and \AuditTestProvPrecision\% precision. Clearance-based membership excludes crossings deeper than the band plus half-thickness; together with reference-clearance exclusions, it hides \AuditTestInvisible\% of simulated crossed pairs. Validation recall and precision are nearly the same.

To bound the benefit of better discovery, an oracle diagnostic supplies ground-truth contact pairs, geometry and local gaps from the queried frame during both corrector training and evaluation. It lowers position RMSE from $\CorDevMeanTest$ to $\OrcMeanTest\mm$, a gain of $\OrcGainVsCorTest\mm$. It leaves $\OrcCrossTest$ spurious crossings per $10^5$ node-frames, more than prediction-based discovery (Tables~\ref{tab:contact} and~\ref{tab:correctors}). Using the metric's symmetric side test matches the one-sided corrector's position RMSE ($\SymMeanTest\mm$) and spurious crossings ($\SymCrossTest$ per $10^5$ node-frames; Table~\ref{tab:correctors}). Suppressing the predictor's own crossings requires pairs found on the predictor's prediction, where those crossings occur.

\subsection{Contact inside the predictor}
\label{app:abl-contact}

Applying the autoregressive variant's gated contact operator (Appendix~\ref{app:abl-ar}) to the provisional shape inside the predictor gave no validation accuracy gain beyond seed variation. On the \YarisData{} test cases, a single-seed unsigned surface builder reached $\YarisDevTestContactSurface\mm$ against the development predictor's $\DefFortyTwoTest\mm$ ($\DefSeedSDTest\mm$ seed s.d.), while other single-seed variants---wall contact ($\YarisDevTestContactWall\mm$), combined surface and wall contact ($\YarisDevTestContactBoth\mm$), signed builders at $5$ and $10\mm$ bands ($\YarisDevTestContactBandTen$--$\YarisDevTestContactBandTenSeedB\mm$), two weight-tied passes ($\YarisDevTestContactIterTwo\mm$), and ten-epoch fine-tuning ($\YarisDevTestContactFT\mm$ against $\YarisDevTestControlFT\mm$ without contact)---did not improve on it.

Geometric gains were also much smaller than the separate corrector's. Surface builders lowered spurious crossings from $\DefCrossFortyTwoTest$ to $\InNetCrossMinTest$--$\InNetCrossMaxTest$ and envelope violations from $\DefEnvFortyTwoTest$ to $\InNetEnvMinTest$--$\InNetEnvMaxTest$ per $10^5$ node-frames (wall contact alone left $\InNetWallCrossTest$), compared with $\CorDevCrossTest$ for the corrector (Table~\ref{tab:contact}). This weak effect accords with low provisional-shape recall (\AuditTestProvRecall\%) and sparse new contact (at most \NewContactMaxShare\% of nodes in any ground-truth frame of one validation case). Penetration penalties inside the predictor hurt: an absolute penetration penalty diverged ($\YarisDevTestContactPenaltyEarly\mm$ at epoch $\PenaltyEarlyEpoch$ to $\YarisDevTestContactPenaltyDiverged\mm$ at epoch $\PenaltyDivergedEpoch$) by penalizing packed folds in the ground truth, and penalizing only excess penetration beyond ground truth raised both position error ($\YarisDevTestContactExcessPenalty$--$\YarisDevTestExcessPenalty\mm$) and envelope violations ($\ExcessCtrlEnvTest$ per $10^5$ node-frames without contact, at $\ExcessCtrlCrossTest$ spurious crossings).

\subsection{Contact edges and wall clamp}
\label{app:contact-controls}
\label{app:projection}

\begin{table}[htb]
  \centering\small
  \caption{Contact edges change geometry at nearly unchanged position error. The corrector and its contact edges, \YarisData{} test cases, all on the development predictor (corrector rows: mean of two corrector seeds on it). Units as in Table~\ref{tab:diagnostics}; envelope violations: node-frames inside another shell's thickness envelope where the ground truth has none, per $10^5$.}
  \label{tab:contact}
  \fitwidth{

\begin{tabular}{@{}lcccccc@{}}
\toprule
 & Position & Accel.\ & \multicolumn{2}{c}{Shell crossings} & Envelope & Wall \\
\cmidrule(lr){4-5}
Model & RMSE (mm) & error (g) & spurious & missed (\%) & violations & crossings \\
\midrule
\DeFormerNC{} & 6.56 & 13.8 & 7.4 & 39 & 133 & 45 \\
\quad + corrector, no contact edges & 6.43 & 10.9 & 6.2 & 30 & 131 & 44 \\
\quad + corrector with contact edges & 6.43 & 10.9 & 1.0 & 19 & 30 & 46 \\
\quad\quad + wall clamp (\DeFormer{}) & 6.43 & 10.9 & 1.0 & 19 & 35 & 0 \\
\bottomrule
\end{tabular}
}
\end{table}

The wall clamp leaves \DeFormer{}'s position RMSE ($\CorClampRMSETest\mm$ on the test cases with and without it, averaged over the network seeds) and shell crossings unchanged at the reported precision. It lowers wall crossings from $\CorNoClampWallTest$ per $10^5$ node-frames to zero, as it would for any model, and raises envelope violations slightly, because the clamped nodes sit within the wall's thickness envelope.

\FloatBarrier

\paragraph{Matched contact-edge comparison.}
To separate message passing on the predicted shape from contact, we also trained the corrector without contact edges on the same predictor (Table~\ref{tab:contact}). The two reach the same position RMSE, $\NcMeanTest$ and $\CorDevMeanTest\mm$ from the predictor's $\DefFortyTwoTest\mm$, and the same acceleration error: the accuracy gain comes from message passing on the predicted shape, not from contact. They differ in geometry. With contact edges, the corrector removes \PctCorCrossVsDefTest\% of the predictor's spurious crossings, halves the share of missed crossings and cuts envelope violations by three quarters. Without them, it removes \NcCrossVsBaseTest\% of the spurious crossings and leaves the envelope violations unchanged.

\FloatBarrier

\section{Evidence behind the design}
\label{app:ablations}\label{app:abl-design}

This appendix keeps the comparisons that justify the final design or bound its claims. We chose the design on validation cases, mostly using a single seed. The \YarisData{} comparisons rescore those checkpoints on untouched test cases, against the \emph{development predictor} used during model development. Test results that differ from the development comparison are stated as such.

\paragraph{Stencil.}
We compared two ways to choose neighbors in the reference configuration: straight-line distance (Euclidean stencils) and shortest distance along mesh edges (geodesic stencils). On \YarisData{}, Euclidean stencils had lower validation error, but geodesic stencils had lower test error. This comparison used frames $1\ms$ apart, $\StrideOneEpochs$ training epochs, and a single training seed per variant. On the test cases, position RMSE was $\YarisDevTestStrideOneGeoAttn\mm$ with geodesic stencils and $\YarisDevTestStrideOne\mm$ with Euclidean stencils. Thus the stencil with lower validation error had higher test error.

\paragraph{Loss.}
Per-axis standardization weights $x{:}y{:}z$ errors in the ratio $1{:}\LossWeightY{:}\LossWeightZ$ on \YarisData{}. It underweights errors along $x$, the impact direction, where most deformation occurs. On the test cases the physical-space loss of Eq.~\eqref{eq:loss} lowers the predictor's position RMSE by \PctYarisPhysicalVsPerAxisTest\%, from $\YarisDevTestAttnPerAxis$ to $\DefFortyTwoTest\mm$. Of the alternatives tried on top of it, L1 ($\YarisDevTestLossLone\mm$), per-frame loss weights ($\YarisDevTestLossFrameweight\mm$) and a relative $L^2$ loss ($\YarisDevTestLossRelLtwo$ and $\YarisDevTestLossRelLtwoSeedB\mm$ for two seeds) did not improve on it. The Huber loss and an edge-consistency term did, at $\YarisDevTestLossHuber$ and $\YarisDevTestLossEdge\mm$, by more than the seed standard deviation. Neither had helped on the validation cases, on which the loss was chosen, and each is a single seed.

\paragraph{Correctors.}
Table~\ref{tab:correctors} compares corrector variants trained on the development predictor. Every per-frame corrector lowered position RMSE by \PctPerFrameCorMinTest--\PctPerFrameCorMaxTest\% while leaving vehicle-centroid error within $\CorCentroidMaxDiffTest\mm$ of the predictor's $\DefCentroidFortyTwoTest\mm$. Contact edges left position RMSE unchanged and cut spurious crossings by a factor of about \NcCorCrossFactorTest{} relative to the mesh-only corrector; switching to the metric's symmetric side test matched the default corrector. Adding a three-frame temporal window or a frame-pair increment loss further reduced acceleration error (to $\WinAccelTest$ and $\PairAccelTest$\,g) at the same position RMSE, while attention and full-trajectory temporal-convolution correctors trailed on both position error and crossings. In a single-seed diagnostic after test scoring, adding explicit first- and second-difference error penalties over frame triplets lowered the pulse-node second-difference error (from $\TempCtrlSecondDiffTest$ to $\TempSecondDiffTest\mm$) but raised position RMSE ($\TempCtrlMeanTest$ to $\TempMeanTest\mm$) and missed crossings (\TempCtrlMissedTest\% to \TempMissedTest\%), trading contact responsiveness for temporal smoothness. \DeFormer{} as reported uses the per-frame MeshGraphNet corrector with contact edges and no temporal window or penalties.

\begin{table}[htb]
  \centering\footnotesize
  \caption{Contact edges reduce spurious crossings at nearly unchanged position error. Correctors on the development predictor, \YarisData{} test cases, mean of two corrector seeds (whose position RMSEs differ by at most a few thousandths of a millimeter), all without the wall clamp. Position RMSE in mm; crossings and envelope violations as in Table~\ref{tab:contact}. The oracle is a diagnostic whose contacts come from the ground truth (Appendix~\ref{app:contact-discovery}).}
  \label{tab:correctors}
  \fitwidth{

\begin{tabular}{@{}P{6.6cm}ccccc@{}}
\toprule
 & Position & Accel.\ & \multicolumn{2}{c}{Shell crossings} & Envelope \\
\cmidrule(lr){4-5}
Corrector & RMSE (mm) & error (g) & spurious & missed (\%) & violations \\
\midrule
none (the development predictor) & 6.560 & 13.8 & 7.4 & 39 & 133 \\
attention (2 local layers + 2 FLARE blocks) & 6.477 & 11.3 & 1.9 & 33 & 56 \\
MeshGraphNet, no contact edges & 6.429 & 10.9 & 6.2 & 30 & 131 \\
MeshGraphNet, contact edges (\DeFormer{}'s corrector) & 6.432 & 10.9 & 1.0 & 19 & 30 \\
\quad with the metric's symmetric side test & 6.431 & 11.0 & 1.0 & 19 & 32 \\
\quad + temporal window & 6.419 & 9.8 & 1.0 & 22 & 33 \\
\quad + frame-pair increment loss & 6.427 & 9.1 & 1.0 & 23 & 30 \\
MeshGraphNet + temporal convolution over all frames & 6.511 & 13.8 & 7.9 & 37 & 147 \\
MeshGraphNet, contacts from the ground truth (oracle) & 6.386 & 10.9 & 3.4 & 28 & 121 \\
\bottomrule
\end{tabular}
}
\end{table}

\paragraph{Other variants.}
Because the predictor's three seeds average $\BenchYarisDefNC\mm$ on the \YarisData{} test cases with a standard deviation of $\DefSeedSDTest\mm$ (development predictor: $\DefFortyTwoTest\mm$), most single-run differences fall within seed variation. In particular, heads predicting rigid motion of the vehicle or its parts ($\YarisDevTestRigidVehicle$ and $\YarisDevTestRigidParts\mm$; a three-seed global-motion head spanning $\YarisDevTestGlobalMotion$--$\YarisDevTestGlobalMotionSeedB\mm$) did not improve beyond seed variation (Section~\ref{sec:limitations}).

Several other training, input and target variations either stayed within seed variation or degraded validation and test error, and were not adopted: regularization and optimization tweaks (EMA, design mixup, local or concrete dropout, a $10^{-4}$ learning rate, stronger weight decay, three-epoch warm-up, larger FLARE++ blocks, training at $1\ms$ stride, and doubling the budget to $\LongBudgetEpochs$ epochs, where validation stopped improving after epoch $\LongBudgetFlatFrom$); extra design encodings beyond nodal thickness (thickness deviations from the training mean, part-pooled tokens and a global design-variable token); and residual targets (residual to the nearest training design and a part-kinematics prior).

\begin{figure}[htbp]
  \centering
  \includegraphics[width=0.66\linewidth]{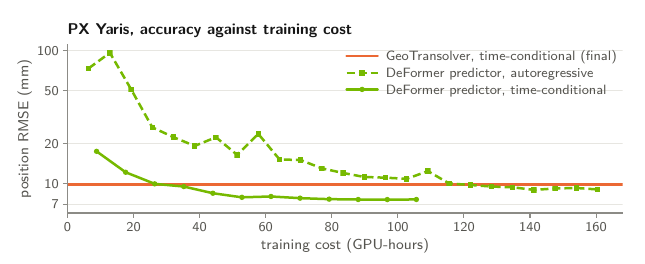}
  \caption{Time-conditional updates are cheaper in this development comparison. The predictor in both modes, \YarisData{} validation position RMSE against training cost on \YarisGPUs{} GPUs, with the development seed and no corrector, and the final position RMSE of the time-conditional GeoTransolver. The two runs also differ in their loss, physical-space for the time-conditional run and per-axis for the autoregressive one.}
  \label{fig:ar}
\end{figure}

\paragraph{The autoregressive variant.}
\label{app:abl-ar}
The same blocks define a rollout model mapping velocity and thickness to acceleration. At each step, a gated contact operator before the global stage detects contact on the rolled-out state. During development it was compared with the time-conditional predictor on the \YarisData{} validation cases (Figure~\ref{fig:ar}). On the \YarisData{} test cases, scored on the frames the rollout predicts (all but the first), the autoregressive predictor of Figure~\ref{fig:ar} reaches $\YarisARAttnTest\mm$. On the same frames, the time-conditional predictor reaches $\YarisTCRolloutFramesTest\mm$ and a time-conditional GeoTransolver $\YarisGeoRolloutFramesTest\mm$. The two runs also differ in their loss, per-axis for the autoregressive one and physical-space for the time-conditional one. With the per-axis loss, the time-conditional predictor reaches $\YarisDevTestAttnPerAxis\mm$ over all frames (Loss paragraph above), so at a matched loss the two modes are comparable and most of the gap above comes from the loss. A time-conditional update costs about a quarter of an autoregressive one ($\CostTCSeconds$ against $\CostARSeconds$\,s; Figure~\ref{fig:ar} plots validation error against training cost). These runs show that the architecture runs autoregressively, not that rollout or contact inside it lowers the error; the time-conditional mode is our default.

\FloatBarrier

\section{Further diagnostics on the test cases}
\label{app:yaris-dev}\label{app:additional}

Unless a paragraph specifies a different scope, the analyses use the \YarisData{} test cases and the protocol models of Table~\ref{tab:main}. These models are GeoTransolver as released and \DeFormer{}, each averaged over its network seeds, with \DeFormer{}'s wall clamp on. The analyses locate where the improvement occurs and what remains.

\begin{figure}[tbp]
  \centering
  \includegraphics[width=0.8\linewidth]{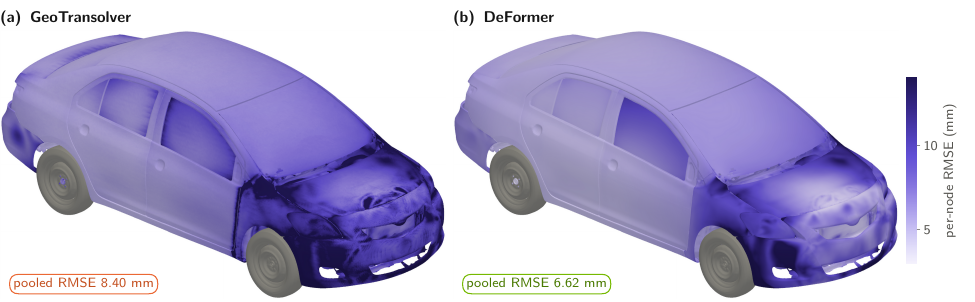}
  \caption{\DeFormer{} has lower and smoother pooled test error. Per-node position RMSE over all \YarisData{} test cases and frames, drawn on the undeformed mesh, averaged over the network seeds of Table~\ref{tab:main}; the number in each panel is the pooled position RMSE. The root-mean-square difference of the per-node RMSE across mesh edges is \GeoRoughTest\,mm for GeoTransolver and \CorRoughTest\,mm for \DeFormer{}, and \DefRoughTest\,mm for the unplotted \DeFormerNC{}.}
  \label{fig:pooled-maps}
\end{figure}

\paragraph{Local noise and motion.}
\label{app:symptoms}
At the first predicted frame, GeoTransolver's position RMSE is $\GeoFirstTest\mm$, \FirstRatioGeoCorTest{} times \DeFormer{}'s $\CorFirstTest\mm$. On the case of Figure~\ref{fig:overview}, the edge difference of the error averaged over frames is \CaseEdgeGeoTest\,mm for GeoTransolver against \CaseEdgeCorTest\,mm for \DeFormer{}, and \CaseEdgeFirstRatioCorTest{} times as large at the first frame. On the per-node RMSE map pooled over all test cases and frames, it is \RoughRatioCorTest{} times as large (Figure~\ref{fig:pooled-maps}). Per frame, the root mean square of GeoTransolver's nodal accelerations is \AccelGeoRatioMinTest--\AccelGeoRatioMaxTest{} times that of the ground truth, and its acceleration error is $\GeoAccelTest$\,g against $\CorAccelTest$\,g for \DeFormer{}.

Most of these reductions already come from the predictor (Section~\ref{sec:results-where}). Averaged over its seeds, the \DeFormerNC{}'s first-frame position RMSE is \PctFirstDefVsGeoTest\% below GeoTransolver's. Its pooled-map edge difference is \RoughRatioTest{} times smaller. Its RMS nodal acceleration is within \PctDefJitterAbsTest\% of the ground truth's.

\paragraph{Gain by frame, case and region.}
\DeFormer{} is more accurate than GeoTransolver at every frame (Figure~\ref{fig:comparison}a), most in relative terms at small deformation, and on \CaseWinsCorTest{} of the \CaseCountTest{} test cases, with a median relative reduction of \CaseMedianReductionCorTest\% (panel b). In the crush zone, the front meter of the vehicle without the wheels, the RMSE falls from \GeoCrushTest{} to \CorCrushTest\,mm (\PctCrushCorVsGeoTest\%). By component (panel c), the front rails, which absorb most of the impact by folding axially, carry the largest error in both models.

\begin{figure}[tbp]
  \centering
  \includegraphics[width=0.9\linewidth]{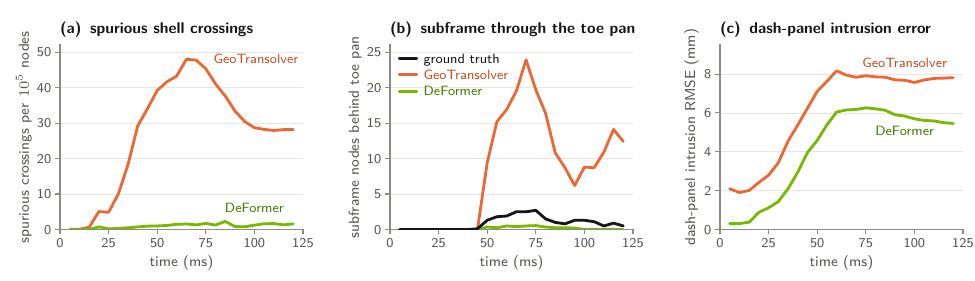}
  \caption{Fewer spurious crossings accompany suppressed true subframe intrusion. Geometric diagnostics over time on the \YarisData{} test cases, in the frames that every case reaches. (a) Spurious shell crossings per $10^5$ nodes in each frame, averaged over the network seeds of Table~\ref{tab:main}. (b) Nodes of the front subframe behind the toe pan or front floor along the crash axis (gap below $-0.5\mm$), per frame and averaged over the cases. (c) RMSE of the dash-panel intrusion field.}
  \label{fig:plausibility}
\end{figure}

\paragraph{Intrusion and the subframe.}
Per frame, a rigid motion of the rockers and B-pillars is fitted separately to the predicted and to the ground-truth positions, and intrusion is the rearward motion of a node relative to this occupant-compartment frame. We analyzed intrusion for one trained GeoTransolver and for the development predictor with its correctors, two corrector seeds each (Figure~\ref{fig:plausibility}b--c). In the ground truth, the dash panel's intrusion peaks at $\FirewallPeakTest\mm$ on average over the test cases. The RMSE of its intrusion field is $\FirewallGeoTest\mm$ for GeoTransolver, $\FirewallDefTest\mm$ for the predictor and $\FirewallCorTest\mm$ for \DeFormer{}, \PctFirewallCorVsGeoTest\% below GeoTransolver.

\paragraph{Structure of the remaining error.}
\label{app:error-structure}
We split the predictor's position error in each of three regions along the crash axis into the region's frame-mean translation and the remainder. Per-region rigid translation accounts for \YarisTranslationalShareTest\% of squared error, averaged over predictor seeds. From $\LateFromMsTest$ to $\LateToMsTest\ms$, whole-vehicle frame-mean translation alone accounts for \DefLateTrShareTest\% of predictor squared error and \CorLateTrShareTest\% of \DeFormer{}'s. The vehicle-centroid error is nearly the same for every model, $\GeoCentroidTest\mm$ for GeoTransolver and $\DefCentroidTest\mm$ for the predictor and for \DeFormer{}. The local stages and the corrector act on local error; this remaining part needs a different remedy.

\paragraph{Component error patterns.}
Pooled errors average over regions that deform very differently, so Figure~\ref{fig:components} maps the error on four structural components. On the \YarisData{} test cases, \DeFormer{}'s RMSE is \CompMinReductionCorTest{} to \CompMaxReductionCorTest\% below GeoTransolver's across the \NumComponents{} components we analyzed. On the dash panel and toe pan, the wall between engine bay and occupant compartment, GeoTransolver's error is high over most of the panel. \DeFormer{}'s concentrates around the large opening and the crossmember above the toe pan, where the panel folds.

\begin{figure}[htbp]
  \centering
  \includegraphics[width=0.92\linewidth]{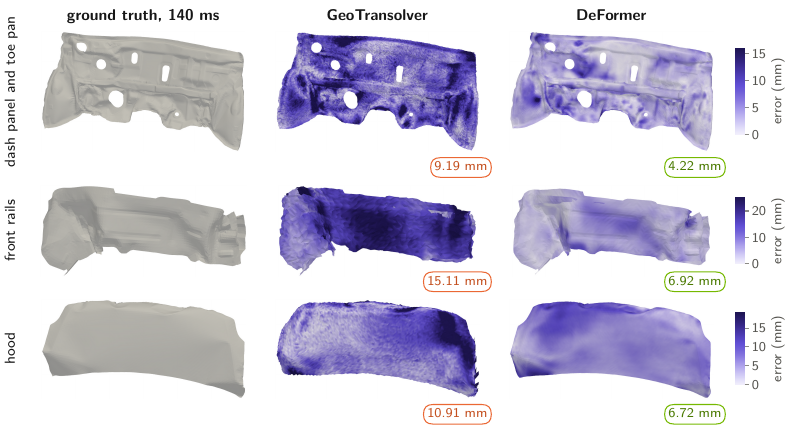}
  \caption{\DeFormer{} lowers position error on these deformed components of \YarisData{} test case~\CaseIDTest{} at $\CaseTimeTest\ms$. Columns show ground truth, GeoTransolver and \DeFormer{}, using the trained models of Figure~\ref{fig:overview}. Color is nodal position error in millimeters; badges give component RMSE at this frame. The rail is the right-hand one, viewed from outside.}
  \label{fig:case-components}
\end{figure}

On the front rail, which absorbs most of the impact by folding axially, both models' error is largest behind the crushed front section and near the rail's rear end. Rigid motion of the rail could produce this pattern (Section~\ref{sec:limitations}). On the A-pillar and the hood, GeoTransolver's error varies on the scale of a few mesh cells and \DeFormer{}'s varies smoothly. On the case of Figure~\ref{fig:overview}, the contrast appears as a crinkled surface in GeoTransolver's prediction and a smooth one in \DeFormer{}'s (Figure~\ref{fig:case-components}).

\paragraph{Kinematic and crossing comparisons.}
Table~\ref{tab:diagnostics} gives the full test comparison, including missed crossings and wall crossings. Relative to released GeoTransolver, \DeFormer{} lowers acceleration error by \PctBenchYarisAccelDefVsGeo\%. The predictor produces \RatioBenchYarisSpurGeoDefNC{} times fewer spurious crossings than GeoTransolver, and \DeFormer{} produces \RatioBenchYarisSpurGeoDef{} times fewer.

\FloatBarrier

\section{Implementation and cost}
\label{app:records}\label{app:implementation}\label{app:kernel}

The fused neighborhood-attention layer computes Eq.~\eqref{eq:attn} without materializing the gathered key and value tensors. Per node and head, it reads the neighbors' keys on the fly, runs an online softmax, as FlashAttention does~\citep{dao2022flashattention}, and saves only the log-sum-exp and the outputs. Its backward pass accumulates key and value gradients with float32 atomic scatter-adds. Autotuned Triton kernels and a chunked PyTorch reference implementation share the derivation.

With checkpointed FLARE blocks~\citep{chen2016checkpointing}, one full-resolution sample fits on one GPU. On a synthetic mesh of $\KernelMeshM$M nodes, a layer's forward/backward pass takes \KernelFusedMs\,ms and \KernelFusedGiB\,GiB with the fused kernel. Materialized gathered tensors take \KernelGatherMs\,ms and \KernelGatherGiB\,GiB. The corrector adds one forward pass of the frozen predictor, one contact search and \CorLayers{} message-passing layers per step.

\paragraph{Full-resolution training.}
For \YarisData{}, the fused kernel fits a sample of $\YarisMeshM$M nodes on one GB300 GPU. With full activation checkpointing of the FLARE blocks and context computation, each time-conditional \DeFormerNC{} update processes a full frame. The median update time is $\CostTCSeconds$\,s, with peak allocated memory of $\CostTCMemory$\,GiB. Training for \YarisEpochs{} epochs takes \YarisWallClockHours\,h on \YarisGPUs{} GB300 GPUs.

\paragraph{Broader impact.}
Fast crash surrogates can shorten vehicle design cycles and widen design exploration, including for safety. They also invite overreliance. A surrogate trained on a vehicle family is not a substitute for a validated FE simulation. The reported test RMSE is $\BenchYarisDef\mm$ for \DeFormer{} on \YarisData{}. This error is far from what certification would require. We see these models as screening tools whose candidates are verified with the solver.

\section{Related work}
\label{app:related-work}

\paragraph{Crash surrogates.}
Crashworthiness assessments follow regulatory and consumer test protocols~\citep{fmvss208,vanratingen2016euroncap}, using explicit FE simulations of a million or more shell elements over $100$ to $150\ms$ that require hours on CPU clusters, with much of the runtime spent on contact between folding surfaces~\citep{belytschko2014nonlinear,lsdyna_manual,nabian2025crash,curtosi2026crash}. Learned crash surrogates have progressed from reduced-order models~\citep{leguennec2018crash} and latent dynamics on simplified meshes~\citep{kneifl2025multihierarchical} to full-mesh deformation fields. MeshGraphNet and Transolver capture the overall deformation of a vehicle body structure~\citep{nabian2025crash}, while \citet{curtosi2026crash} combined mesh message passing, geometry-aware global attention and sparse contact-aware correction in an autoregressive model and noted local noise when using geometry-aware attention alone. On full-vehicle crash benchmarks, GeoTransolver~\citep{adams2026geotransolver} with FLARE attention~\citep{puri2026flare} outperformed Transolver and the original GeoTransolver, and time-conditional training reduced per-epoch cost relative to autoregressive rollouts at similar accuracy~\citep{akhare2026crash}.

\paragraph{Shared-summary operators.}
Neural operators that scale to irregular meshes compress the point set into a compact latent set~\citep{kovachki2023neuraloperator}: Transolver into learned slices~\citep{wu2024transolver,luo2025transolverpp}, FLARE into learned queries~\citep{puri2026flare,jaegle2021perceiver} and AB-UPT into anchor points~\citep{alkin2025abupt}, while GNOT uses normalized linear attention~\citep{hao2023gnot}. GeoTransolver~\citep{adams2026geotransolver} augments these summaries with multi-scale reference-geometry context. Across this family, nodes interact only through fixed-size shared summaries decoded node-wise (Appendix~\ref{app:proofs}).

\paragraph{Local and global processing.}
Existing hybrid architectures run message passing and global attention in parallel within every block~\citep{rampasek2022gps}, surround a long-range processor with local operators that change the discretization~\citep{li2023gino,alkin2024upt,lam2023graphcast}, or restrict attention to local windows or neighborhoods~\citep{liu2021swin,hassani2023natten,zhao2021pointtransformer,zhdanov2025erwin}. \DeFormer{} instead places neighborhood attention on the full mesh around an unchanged global stage.

\paragraph{Learned contact.}
Autoregressive learned simulators of deformable bodies discover contact on the current rollout state via world edges between nearby nodes~\citep{pfaff2021meshgraphnets}, face--face interactions~\citep{allen2023fignet} or contact edges in hierarchical mesh transformers~\citep{yu2024hcmt}. Because a time-conditional model has no prior deformed state at inference, \DeFormer{} uses a decoupled MeshGraphNet corrector that detects node--facet pairs on the predictor's output, analogous to contact detection on a predicted configuration in explicit FE solvers~\citep{belytschko2014nonlinear,lsdyna_manual}.

\FloatBarrier

\end{document}